\documentclass[10pt,twocolumn,letterpaper]{article}
\usepackage[pagenumbers]{cvpr}
\usepackage{booktabs,multirow,colortbl,array,tabularx}
\usepackage{xspace}
\usepackage{amsmath,amssymb}
\usepackage{microtype}
\usepackage{needspace}
\usepackage{placeins}
\usepackage{tikz}
\usetikzlibrary{arrows.meta,positioning,calc,shapes.geometric}
\definecolor{rowhi}{gray}{0.95}
\definecolor{ink}{HTML}{20354B}
\definecolor{imageblue}{HTML}{3C6D9C}
\definecolor{textgreen}{HTML}{36776B}
\definecolor{batchgold}{HTML}{AF7429}
\newcommand{\ours}{EffiMem\xspace}
\newcommand{\oursfb}{EffiMem-FB\xspace}
\newcommand{\learnedjoint}{\textnormal{Learned Joint}\xspace}

\newcommand{\stddev}[1]{{\fontsize{6}{7}\selectfont$\pm$#1}}
\newcommand{\cvprFigureFont}{\fontfamily{phv}\fontseries{m}\fontshape{n}\fontsize{9}{10.5}\selectfont}

\newcommand{\startSupplementaryMaterial}{%
  \clearpage
  \twocolumn[{%
    \centering
    {\Large\bfseries Appendix\par}%
    \vspace{1em}%
  }]%
  \appendix
  \setcounter{figure}{0}%
  \setcounter{table}{0}%
  \setcounter{equation}{0}%
  \renewcommand{\thefigure}{S\arabic{figure}}%
  \renewcommand{\thetable}{S\arabic{table}}%
  \renewcommand{\theequation}{S\arabic{equation}}%
  \renewcommand{\theHfigure}{supp.\arabic{figure}}%
  \renewcommand{\theHtable}{supp.\arabic{table}}%
  \renewcommand{\theHequation}{supp.\arabic{equation}}%
}

\definecolor{cvprblue}{rgb}{0.21,0.49,0.74}
\usepackage[pagebackref,breaklinks,colorlinks,allcolors=cvprblue]{hyperref}
\hypersetup{
  pdftitle={EffiMem: Efficient Multimodal Agent Memory through Joint Fidelity and Cache Optimization},
  pdfauthor={Hongjun Liu, Shuyu Chen, Kaiser Sun, Ruohao Li, Chen Zhao}
}

\usepackage[table]{xcolor}

\definecolor{tblHeader}{RGB}{246,247,250}
\definecolor{tblMethod}{RGB}{235,242,252}
\definecolor{tblSave}{RGB}{225,242,232}
\definecolor{tblOver}{RGB}{252,235,232}
\definecolor{tblAccent}{RGB}{45,91,153}

\newcommand{\methodcell}[1]{\cellcolor{tblMethod}#1}
\newcommand{\overcell}[1]{\cellcolor{tblOver}#1}
\newcommand{\savecell}[1]{\cellcolor{tblSave}#1}
\newcommand{\strongsavecell}[1]{\cellcolor{tblSave}\textbf{#1}}

\definecolor{tradeoffPurple}{RGB}{239,231,250}
\definecolor{bestLavender}{RGB}{239,231,250}

\title{\ours: Efficient Multimodal Agent Memory through Joint Fidelity \\ 
and Cache Optimization}
\author{%
  \textbf{Hongjun Liu}\textsuperscript{1}\quad
  \textbf{Shuyu Chen}\textsuperscript{2}\quad
  \textbf{Kaiser Sun}\textsuperscript{3}\quad
  \textbf{Ruohao Li}\textsuperscript{4}\quad
  \textbf{Chen Zhao}\textsuperscript{1}\\[0.45em]
  {\normalsize\textsuperscript{1}\,New York University\qquad
  \textsuperscript{2}\,University of Illinois at Urbana-Champaign}\\[0.15em]
  {\normalsize\textsuperscript{3}\,Johns Hopkins University\qquad
  \textsuperscript{4}\,HKUST (Guangzhou)}\\[0.55em]
  {\small
  \href{https://holayan.github.io/EffiMem_Code/}{%
    \textcolor[RGB]{246,133,106}{\textbf{Project Website}}}\quad
  \textbar\quad
  \href{https://github.com/HolaYan/EffiMem_Code}{%
    \textcolor[RGB]{99,102,241}{\textbf{GitHub Repository}}}}%
}

\begin{document}
\raggedbottom
\maketitle
\begin{abstract}
Multimodal agents rely on historical visual observations to support long-horizon decisions, yet retaining such evidence incurs growing context, key--value (KV) cache, and execution costs.
Effective memory management must preserve decision-relevant information at appropriate fidelity while accounting for the cost of updating cached history.
We introduce \ours, a framework that integrates compression-conditioned visual adaptation, loss-guided memory allocation, and cache-aware execution.
\ours supports multiple historical representation levels, jointly optimizes memory fidelity and rewrite boundaries according to predicted decision loss and serving cost, and consolidates memory updates through shared suffix reconstruction.
Across AndroTMem-Bench and MMLongBench-Doc, our fixed-batch memory controller matches or improves upon performance using the full history while reducing execution time by 61–87\%, with additional savings in resident KV usage and uncached computation.
Joint planning further reduces historical memory and uncached computation relative to matched serial control, with comparable GUI completion.
Our results establish that jointly optimizing memory fidelity and cache-aware execution is an effective approach to reducing the cost of long-horizon multimodal agents while preserving task performance.
\end{abstract}

\section{Introduction}
\label{sec:intro}

\begin{figure}[t]
  \centering
  \includegraphics[width=\linewidth]{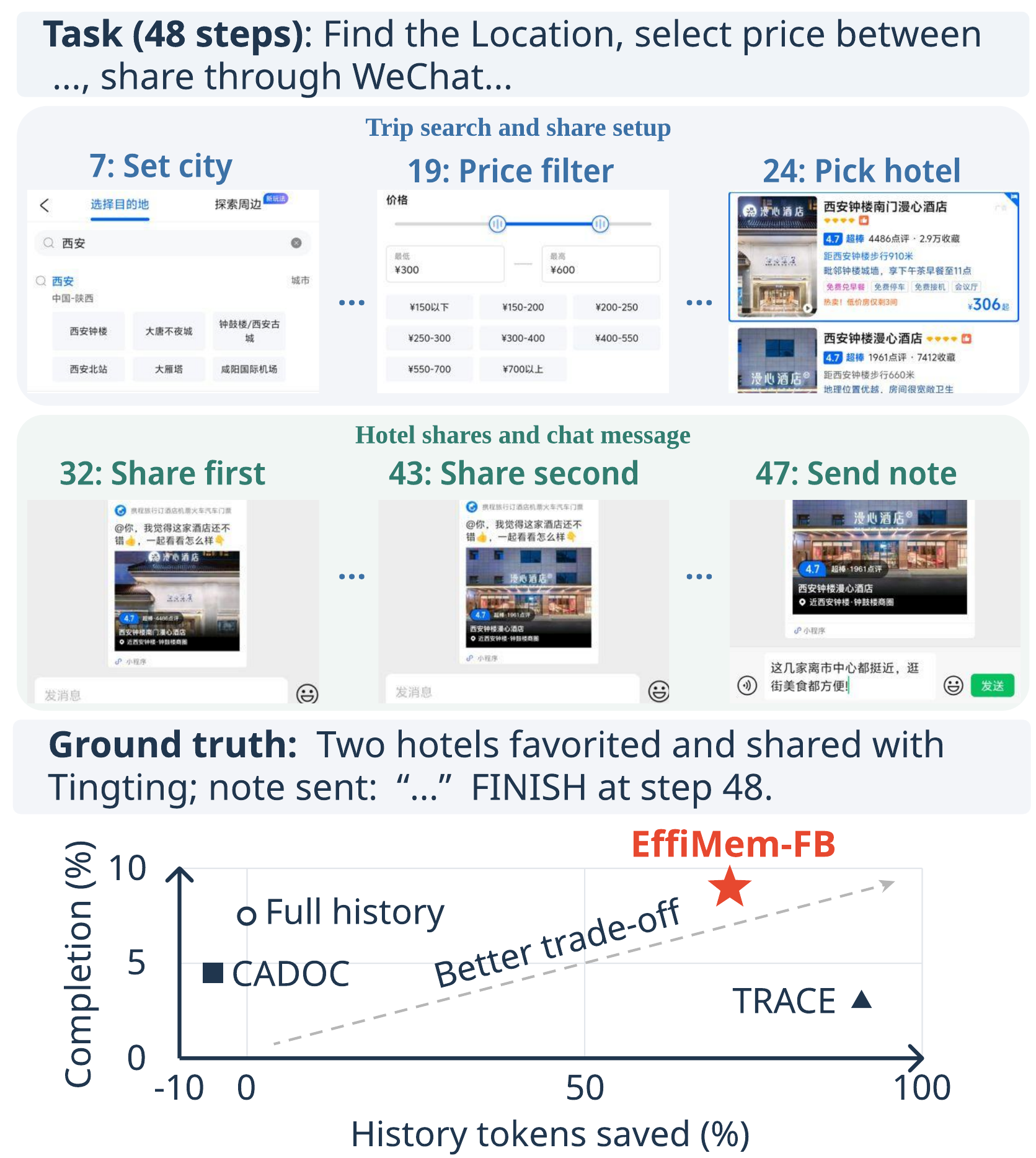}
  \vspace{-6mm}
\caption{Long-horizon GUI task and quality--memory trade-off. Top: Selected screens and expected outcome of a 48-step hotel-search and sharing task. Bottom: First-\textsc{finish} completion versus historical-token savings on AndroTMem-Bench replay episodes.}
\vspace{-4mm}
\label{fig:motivation}
\end{figure}

Multimodal agents increasingly perform long-horizon tasks in visually rich environments, from graphical user interfaces (GUIs) to complex multi-page documents, where later decisions often depend on earlier observations and cross-page evidence~\cite{androtmem,xldocbench}. Recent multimodal memory systems have explored organizing, selectively retaining, and retrieving visual and textual experiences across extended interactions~\cite{m3agent2026,memgallery2026,mementogui,palui2026}. However, retaining full visual histories increases context lengths, key--value (KV) cache demands, and inference costs, while text-only summaries may discard fine-grained visual details, layouts, and evolving interface states~\cite{memeye2026,dmvbench2026}. This raises a central question: \emph{how can multimodal agents preserve decision-relevant historical evidence while substantially reducing memory and execution costs?} 

Recent research suggests three complementary principles for designing effective multimodal agent memory. \emph{First, memory should be decision-aware}: historical observations contribute differently to future actions, motivating selective preservation according to their downstream utility~\cite{causalcache,memo,focusmem}. \emph{Second, memory should be fidelity-adaptive}: different observations require different levels of visual detail, making it important to balance compact representations against the loss of spatial and visual evidence~\cite{visionzip,foveated,dmvbench2026}. \emph{Third, memory management should be execution-aware}: modifying historical context can invalidate cached suffixes and trigger costly recomputation, while cache residency and reuse further influence actual inference costs~\cite{refold,cadoc,patchkv2026,kvflow2025}. Together, these principles indicate that effective multimodal memory management must coordinate \emph{what to preserve, how faithfully to represent it, and how efficiently to update it}.

\begin{figure*}[t]
  \centering
  \includegraphics[width=\linewidth]{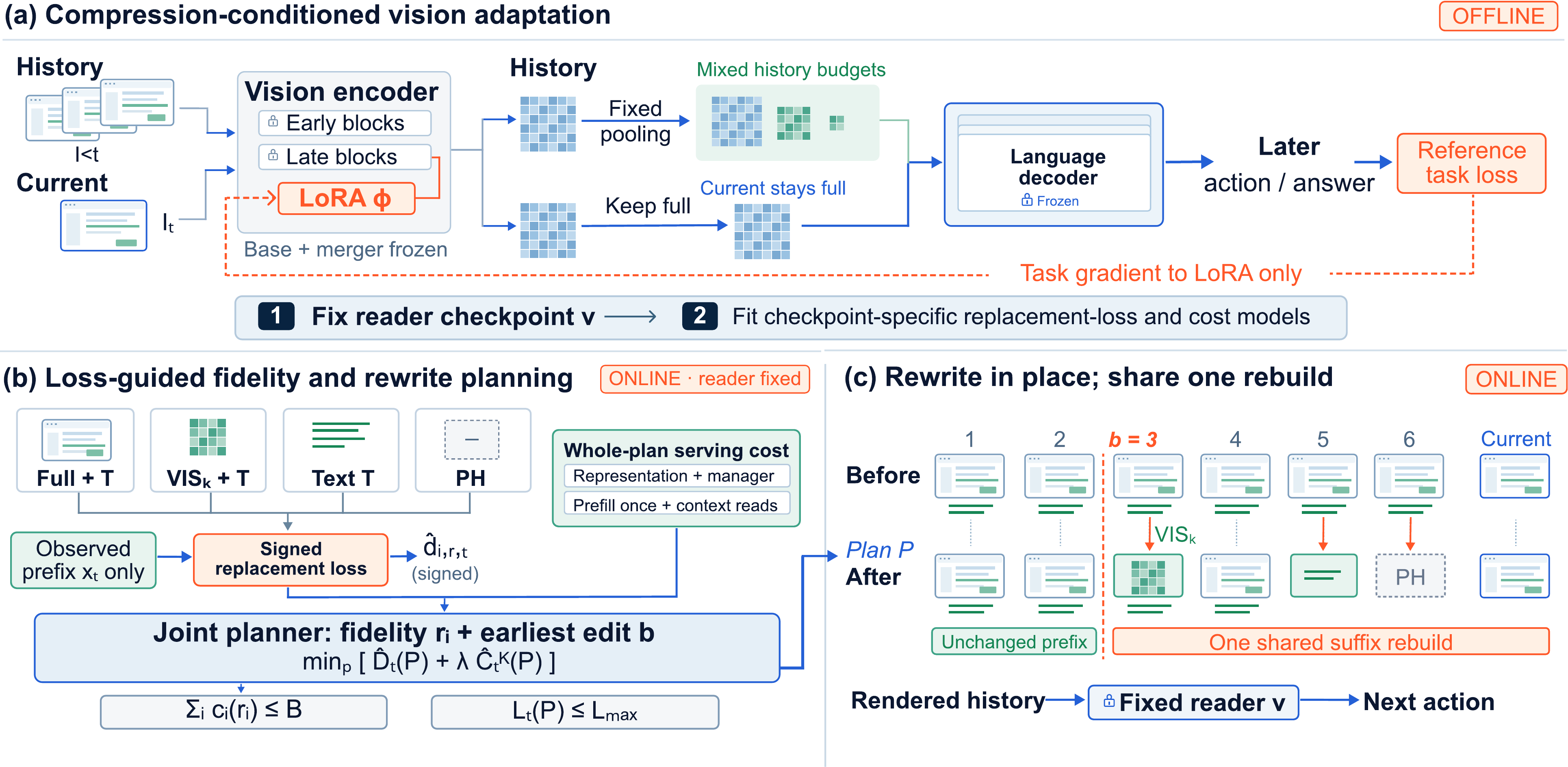}
  \vspace{-8mm}
\caption{
    {Overview of \ours.}
    (a) Train vision LoRA across mixed history budgets while keeping the current observation full. Then fix the vision--language reader $v$ and fit its replacement-loss and serving-cost models.
    (b) Jointly select historical visual fidelity and the earliest edit $b$ using predicted loss and serving cost, under history and complete-input limits.
    (c) Apply the plan in the original slots, preserve actions and feedback, reuse the unchanged prefix, and rebuild the suffix once before calling the fixed reader $v$.
    }
    \vspace{-4mm}
\label{fig:overview}
\end{figure*}

Building on these principles, we introduce \ours, a framework that integrates adaptive visual representations, decision-aware memory allocation, and cache-aware execution, as illustrated in \cref{fig:overview}. The framework maintains historical observations in their original interaction order while supporting multiple fidelity levels, ranging from full and compact visual features to source text and provenance placeholders. To preserve useful information under compression, \ours\ first employs compression-conditioned visual adaptation, training lightweight vision adapters across mixed history budgets while keeping the base model frozen. A loss-guided controller then jointly determines the representation fidelity of historical observations and the earliest rewrite position, balancing predicted downstream decision loss against the serving cost of complete memory updates. Finally, an in-place executor preserves reusable cached prefixes and applies memory modifications through a single shared suffix reconstruction, avoiding redundant computation. These components coordinate what information to retain, how faithfully to represent it, and how efficiently to update it, connecting multimodal memory quality with execution efficiency.

We evaluate \ours\ across GUI and document benchmarks with multiple vision-language model readers, measuring task quality alongside historical memory size, KV-cache residency, uncached computation, and end-to-end execution time.
On AndroTMem-Bench and MMLongBench-Doc, our fixed-batch memory controller achieves comparable or better performance than full history while requiring only $0.13\times$ and $0.39\times$ the execution time, respectively. It further reduces uncached computation to $0.14\times$ on AndroTMem-Bench and resident KV usage to $0.73\times$ on MMLongBench-Doc.
Compared with reproduced external baselines, these results demonstrate a favorable balance between task quality and memory efficiency. Furthermore, on AndroTMem-Bench, joint fidelity and rewrite planning reduces historical memory from $4{,}740$ to $2{,}387$ tokens per call and uncached work from $57.2$K to $37.8$K tokens per task relative to a matched serial controller, while maintaining the same $8.5\%$ first-\textsc{finish} completion. Additional analyses examine the effects of memory budgets and visual adaptation on evidence preservation and downstream performance.

Our contributions are threefold. \textbf{(1) Adaptive multimodal agent memory.} We introduce a framework combining variable-fidelity historical representations with compression-conditioned visual adaptation to preserve decision-relevant evidence under constrained memory budgets. \textbf{(2) Joint decision- and execution-aware optimization.} We develop a loss-guided controller that jointly selects memory fidelity and rewrite boundaries, together with in-place execution that accounts for KV-cache reuse and shared reconstruction costs. \textbf{(3) Quality--efficiency evaluation.} We evaluate multimodal memory management across GUI and document tasks, demonstrating substantial reductions in execution cost while analyzing the trade-offs among task quality, representation fidelity, and memory-update efficiency.

\section{Related Work}
\label{sec:related}

\noindent\textbf{Decision-aware multimodal memory.}
Recent studies emphasize preserving historical evidence according to its relevance to future decisions. PAL-UI enables active retrieval of previous GUI screenshots~\cite{palui2026}, while multimodal filesystem memory organizes past interactions through searchable records~\cite{mfm2026}. DMV-Bench further highlights the importance of visual details that cannot be recovered from text alone~\cite{dmvbench2026}. Beyond retrieval and consolidation, \ours\ estimates the downstream decision-loss changes induced by memory replacement, enabling context-dependent evidence allocation within the original interaction history.

\begin{table}[t]
\centering
\caption{
{Mechanism-level comparison with related work.}
Rows are grouped into decision-aware memory, multimodal representation
and KV compression, and cache-aware context editing.
}
\vspace{-3mm}
\label{tab:related:comparison}
\footnotesize
\renewcommand{\arraystretch}{1.0}
\setlength{\tabcolsep}{3pt}
\newcommand{\y}{\textcolor{tblAccent}{$\checkmark$}}
\newcommand{\n}{\textcolor{black!30}{--}}
\newcommand{\hd}[2]{\scriptsize\textbf{\begin{tabular}[b]{@{}c@{}}#1\\#2\end{tabular}}}

\begin{tabularx}{\columnwidth}{@{}X*{6}{c}@{}}
\toprule
\rowcolor{tblHeader}
\textbf{Method}
& \hd{Orig.}{slots}
& \hd{Shared}{budget}
& \hd{Outcome}{guided}
& \hd{KV-}{aware}
& \hd{Cost-}{guided}
& \hd{Joint}{plan} \\
\midrule
CausalCache~\cite{causalcache} & \n & \n & \y & \n & \n & \n \\
MEMO~\cite{memo}               & \n & \y & \y & \n & \n & \n \\
\addlinespace[2pt]
VERA~\cite{vera}               & \n & \y & \n & \n & \n & \n \\
GUI-KV~\cite{guikv}            & \n & \n & \n & \y & \n & \n \\
\addlinespace[2pt]
ReFold~\cite{refold}           & \y & \n & \n & \y & \n & \n \\
CADOC~\cite{cadoc}             & \y & \n & \n & \y & \y & \n \\
PatchKV~\cite{patchkv2026}     & \n & \n & \n & \y & \n & \n \\
\midrule
\oursfb                        & \y & \y & \n & \y & \n & \n \\
\rowcolor{tblMethod}
\textbf{\ours\ (ours)}         & \y & \y & \y & \y & \y & \y \\
\bottomrule
\end{tabularx}

\par\smallskip
{\scriptsize\raggedright
\textbf{Orig.\ slots}: history positions are preserved.
\textbf{Shared budget}: one budget covers visual and text memory.
\textbf{Outcome-guided}: fidelity is set by downstream supervision.
\textbf{KV-aware}: cache reuse or rebuild is handled.
\textbf{Cost-guided}: rebuild cost steers edits.
\textbf{Joint plan}: fidelity and the earliest rewrite boundary are chosen jointly.
\checkmark\,documented; --\,not explicitly established.\par}
\vspace{-4mm}
\end{table}

\noindent\textbf{Fidelity-adaptive memory representations.}
Recent approaches explore compact multimodal representations through budget-aware visual layouts~\cite{memocr2026}, visualized textual memory~\cite{vizomem2026}, and image-based trajectory encoding~\cite{ocrmemory2026}. In contrast, \ours\ manages source-native GUI and document observations across multiple visual fidelity levels, preserving consistent source text while adapting visual features to compressed histories. This enables flexible evidence preservation without relying on a single representation.

\noindent\textbf{Execution-aware memory and KV-cache management.}
KVFlow, CacheScout, and KVTether improve cache management using workflow structure, execution patterns, or message lifecycles~\cite{kvflow2025,cachescout2026,kvtether2026}. PatchKV addresses KV recovery after context edits~\cite{patchkv2026}, while ReFold and CADOC consider prefix stability and reconstruction costs during history updates~\cite{refold,cadoc}. Unlike approaches that primarily optimize cache management or update scheduling, \ours\ jointly selects memory fidelity and rewrite boundaries based on predicted decision loss and complete-plan serving cost, with in-place execution and shared suffix reconstruction. 

\section{\ours}
\label{sec:method}

In this section, we introduce \ours\ and describe its three core components for efficient multimodal agent memory management, as shown in \cref{fig:overview}.

\subsection{Overview}
\label{sec:method:overview}

Efficient multimodal agent memory should preserve evidence according to its downstream decision value, support different levels of visual fidelity, and account for the execution cost of memory updates. Guided by these three principles, \ours\ integrates compression-conditioned visual adaptation, loss-guided fidelity and rewrite planning, and cache-aware in-place execution.
The framework follows an offline-to-online workflow. Offline, visual adaptation prepares representations for different compression levels, after which a fixed reader is used to calibrate replacement-loss and serving-cost models. Online, these models jointly guide the selection of historical representations and their rewrite boundary under memory and context budgets. Finally, an in-place executor applies the selected modifications while preserving reusable cached prefixes and sharing suffix reconstruction. Throughout this process, historical observation slots and their surrounding interactions remain intact, and the current observation is retained at full fidelity.

\subsection{Compression-Conditioned Visual Adaptation}
\label{sec:method:training}
\label{sec:method:candidates}

Historical observations may be needed at different levels of detail as an agent's memory budget and decision context evolve. To support such flexibility, \ours\ maintains multiple representations of historical visual evidence and adapts visual features to remain useful under compression.

\noindent\textbf{Multimodal memory representations.}
At step $t$, let $H_t$ denote the available history of observations, source text, actions, and feedback, and let $x_t$ additionally include the task instructions. Each historical observation $o_i$, $i<t$, retains its original slot and source identity, with representations ranging from full visual evidence and source text (\textit{Full+T}) to compact visual features with the same text (\textit{VIS}$_k$\textit{+T}), source text alone (\textit{Text}), and provenance placeholders (\textit{PH}). Here, $T_i$ denotes available source-derived information, such as GUI text or extracted document text. Sharing the same $T_i$ across visual levels isolates visual fidelity from text availability, while placeholders preserve source identity without retaining the observation payload. Representations must be source-available and compatible with the reader's visual interface. Native thumbnails and pooled features are treated as distinct compression interfaces.

\noindent\textbf{Compression-conditioned adaptation.}
Rather than relying solely on visual features learned from full-resolution inputs, we adapt the vision encoder under mixed-fidelity histories. We introduce lightweight LoRA parameters $\phi$ into late vision blocks, while the original vision weights, native merger, and language decoder remain frozen~\cite{lora}. The encoder and merger produce reader-facing features $F_i$, which are compressed through a fixed differentiable pooling operator:
\begin{equation}
    F_i=V_\phi(o_i),
    \qquad
    M_i^{(k)}=P_k(F_i).
    \label{eq:visualpool}
\end{equation}
The pooling operator $P_k$ maps features to supported compact visual grids while preserving the reader's spatial and positional interfaces. Full fidelity uses the identity mapping, and the current observation retains its complete visual representation.

\noindent\textbf{Learning from mixed-fidelity histories.}
A fixed causal allocator samples historical representation assignments $s$ across different memory budgets, combining full images, compact visual features, source text, and placeholders. Full-history samples are also included to maintain exposure to uncompressed observations. Given a reference action or answer $y_t^\ast$, we optimize
\begin{equation}
    \mathcal L_{\rm hist}(\phi)=
    \mathbb E_{(H_t,y_t^\ast),s}
    \left[
    -\frac{
    \log p_{\theta,\phi}
    \left(y_t^\ast\mid\widetilde H_t(\phi,s)\right)
    }{|y_t^\ast|}
    \right],
    \label{eq:historytrain}
\end{equation}
where $\theta$ denotes frozen base parameters and $\widetilde H_t(\phi,s)$ is the rendered input under the sampled assignment. Assignments remain fixed during differentiation, while gradients propagate through the frozen merger and decoder to the vision adapters. Historical observations contribute visual gradients when their selected representations retain image features. Reference outputs provide offline supervision without entering earlier observations' encoding inputs.

For Qwen3-VL-8B, we use rank-16 LoRA in vision blocks 23--26 and train with history budgets of 4K, 8K, and 16K tokens, with a full-history sampling probability of $0.25$. The full-history training control shares the same supervision and adaptation configuration. Additional training details are provided in the supplement.

After adaptation, the reader checkpoint and representation interface are fixed before calibrating replacement-loss predictors and serving-cost profiles. This ensures that subsequent memory decisions are evaluated using the same reader and representation interface, without online parameter updates. With the checkpoint fixed, encoded visual features can be reused to materialize supported compression levels.

\subsection{Loss-Guided Fidelity and Rewrite Planning}
\label{sec:method:predictor}
\label{sec:method:planner}
\label{sec:method:search}
\label{sec:method:impl}

Selecting which observations to compress cannot be separated from deciding when to update memory. Replacing an early observation may reduce retained context but invalidate a long cached suffix, whereas changing later observations may preserve more reusable context. Once a rewrite is necessary, however, additional modifications within the affected suffix can share reconstruction. \ours\ therefore evaluates memory fidelity and rewrite scope jointly.

\noindent\textbf{Memory planning under resource constraints.}
Let $P=(r_i)_{i<t}$ assign a representation to each historical observation, and let $S_t$ denote the current assignment. The token cost $c_i(r_i)$ includes visual positions, source text, and markers, while $L_t(P)$ denotes the complete rendered input length. We consider legal, non-expanding assignments in the feasible set $\mathcal F_t$, satisfying
\begin{equation}
    \sum_{i<t}c_i(r_i)\le B,
    \qquad
    L_t(P)\le L_{\max},
    \label{eq:budget}
\end{equation}
where $B$ bounds managed history, including placeholders, and $L_{\max}$ bounds the complete input, including instructions, protected interactions, and the full current observation, with generation capacity reserved.

For a changed plan $P$, define its earliest edited observation as $b(P)=\min\{i:r_i\ne S_{t,i}\}$. This determines the first potentially affected history slot, while the actual cache-reuse boundary depends on rendered prefix identities.

\noindent\textbf{Decision-aware replacement loss.}
We estimate the downstream effect of changing a historical representation through offline interventions on a fixed reader $v$. For slot $i$ and candidate $r$, we compare reference-output losses before and after replacement, holding the remaining history and reference trajectory fixed:
\begin{equation}
\begin{split}
    d_{i,r,t}^{v}
    =\sum_{u\in\mathcal U_t}w_{t,u}
    \big[
    &\ell_v(y_u^\ast;H_u^{S_t,i\to r})
    -\ell_v(y_u^\ast;H_u^{S_t})
    \big],
\end{split}
\label{eq:losslabel}
\end{equation}
where $\mathcal U_t$ contains the affected current decision and sampled later reference decisions, $\ell_v$ is token-normalized reference loss, and $w_{t,u}\ge0$ with $\sum_u w_{t,u}=1$. The signed difference captures both detrimental and beneficial replacements, allowing compression to reduce loss when redundant or distracting evidence is removed. Future reference information is used only for offline supervision.

Because the value of an observation depends on evidence retained elsewhere, a predictor $\widehat d_\psi$ conditions on the observed context $x_t$, current assignment $S_t$, and candidate features and costs. For a complete memory plan, its predicted decision-loss change is
\begin{equation}
\begin{split}
    \widehat D_t(P)
    ={}&
    \sum_{i:r_i\ne S_{t,i}}
    \widehat d_\psi(i,r_i,x_t,S_t)
    +\widehat J_\omega(P,x_t,S_t),
\end{split}
\label{eq:planrisk}
\end{equation}
where the optional interaction residual $\widehat J_\omega$ captures joint effects beyond the sum of individual replacements. It is learned from multi-entry intervention labels when enabled and set to zero otherwise, with $\widehat D_t(S_t)=0$.

\noindent\textbf{Complete-plan serving cost.}
Retaining fewer historical tokens does not necessarily reduce inference cost, since memory edits may invalidate cached context. We therefore estimate the serving cost of complete plans rather than measuring compression alone. Let $\widehat h_t(P)$ denote the predicted reusable-prefix length and $\widehat U_t(P)=L_t(P)-\widehat h_t(P)$ the estimated uncached input. The serving-cost model is
\begin{equation}
\begin{split}
    \widehat C_t^K(P)
    ={}&
    \widehat C_t^{\rm aux}(P)
    +g_\xi^{\rm pre}
    \big(L_t(P),\widehat U_t(P)\big)\\
    &+K\,g_\xi^{\rm read}
    \big(L_t(P),\widehat o_t\big),
\end{split}
\label{eq:plancost}
\end{equation}
where $\widehat C_t^{\rm aux}$ accounts for unpaid representation preparation, transfers, and controller overhead. The prefill term covers newly appended input and shared suffix reconstruction, while the read term approximates context-dependent decoding over $K$ reference reads. The output-load estimate $\widehat o_t$ uses previous calls, and no future task information enters online cost estimation. Even a feasible no-op incurs current-call processing and management costs.

\noindent\textbf{Joint fidelity and rewrite optimization.}
We jointly select historical representations and their rewrite boundary by minimizing predicted decision loss and complete-plan serving cost:
\begin{equation}
    P_t^\star\approx
    \arg\min_{P\in\mathcal F_t}
    \left[
    \widehat D_t(P)
    +\lambda\widehat C_t^K(P)
    \right],
    \label{eq:planner}
\end{equation}
where $\lambda$ controls the quality--efficiency trade-off and is selected on development data.

The bounded solver enumerates candidate earliest rewrite positions and searches over representation assignments within each editable suffix. For a candidate boundary, earlier slots remain unchanged, and a cost-diversified beam search explores feasible replacements. A feasible no-op, a low-cost completion, and the prepared serial proposal are protected from ordinary pruning. Finalists are rendered through the actual processor to verify memory constraints and cache identities before selection. No-op remains available whenever it satisfies the hard constraints. Further solver details and matched serial controls are provided in \cref{sec:supp:controller}.

\subsection{In-Place Execution and Cache Reuse}
\label{sec:method:execution}
\label{sec:method:cost}

Once a memory plan is selected, \ours\ applies all replacements together in their original history slots. The observation order, past actions, feedback, and current full-fidelity observation remain unchanged. Rather than independently reconstructing each modified entry, the executor preserves the prefix preceding the first changed cache identity and rebuilds the affected suffix once. Unchanged observations within this suffix share the same reconstruction. The resulting memory assignment is retained, and subsequent interactions are appended until another update is selected, without changing the reader's native KV format.

\noindent\textbf{Cache reuse and measured efficiency.}
Actual cache reuse depends on prefix identities, block alignment, residency, and eviction, which may differ from the planner's estimates. When backend counters expose the reused-prefix length $h_t$, the actual uncached input is $U_t=L_t(P_t^\star)-h_t.$
We measure $h_t$ independently of its prediction $\widehat h_t(P_t^\star)$. Reusing cached prefixes reduces prefill computation, but context-dependent decoding costs remain~\cite{vllmapc}.

We separately report resident KV-cache occupancy, uncached input, and complete task runtime under the specified stopping rule. Runtime includes representation preparation, transfers, controller operations, tools, and reader calls, including no-op requests. Active KV, resident cached prefixes, and preallocated capacity are distinguished where backend measurements permit. This separates predicted serving costs from realized savings and enables consistent evaluation of memory quality and execution efficiency.

\section{Experiments}
\label{sec:exp}
\definecolor{resultsblue}{HTML}{164B81}
\definecolor{resultsorange}{HTML}{B74608}
\definecolor{budgetover}{HTML}{F3BE75}
\newcommand{\experimentLabelFont}{\cvprFigureFont\fontsize{8.5}{10}\selectfont}
\tikzset{
  experiment plot/.style={x=1pt,y=1pt,font=\experimentLabelFont,text=ink,
    every node/.style={inner sep=0pt}},
  experiment grid/.style={draw=ink!16,line width=.35pt},
  experiment reference/.style={draw=ink!65,line width=.6pt,densely dashed},
  experiment mark/.style={minimum size=5.2pt,line width=.85pt},
  score point/.style={circle,fill=resultsblue,draw=resultsblue},
  score estimate/.style={circle,fill=white,draw=resultsblue},
  transfer point/.style={rectangle,fill=resultsorange,draw=resultsorange,minimum size=4.8pt},
  transfer estimate/.style={rectangle,fill=white,draw=resultsorange,minimum size=4.8pt},
  budget four/.style={score point},
  budget eight/.style={rectangle,fill=resultsblue,draw=resultsblue},
  budget sixteen/.style={regular polygon,regular polygon sides=3,fill=resultsblue,draw=resultsblue},
  compact quality axis/.style={shift={(146,0)},x=5pt},
  compact time axis/.style={shift={(170,0)},x=50pt},
  compact kv axis/.style={shift={(247,0)},x=43pt},
  compact contrast axis/.style={shift={(422,0)},x=11pt},
}

\newcommand{\resultaxis}[6]{
  \foreach \tick in {#6} {
    \draw[experiment grid] (\tick,#3) -- (\tick,#4);
    \node[anchor=north,font=\experimentLabelFont] at (\tick,{#3-3}) {\tick};
  }
  \draw[experiment reference] (#5,#3) -- (#5,#4);
  \draw[experiment grid] (#1,#3) -- (#2,#3);
}

\newcommand{\resultmark}[3]{\node[experiment mark,#1] at (#2,#3) {};}
\newcommand{\resultinterval}[4]{
  \draw[draw=#4,line width=.95pt]
    (#1,{#3-2}) -- (#1,{#3+2})
    (#1,#3) -- (#2,#3)
    (#2,{#3-2}) -- (#2,{#3+2});
}

\newcommand{\budgetResourceCell}[3]{
  \def\missingRatio{na}%
  \edef\cellRatio{#3}%
  \ifx\cellRatio\missingRatio
    \def\cellFill{black!8}%
    \def\cellLabel{\textendash}%
  \else
    \pgfmathtruncatemacro{\cellStrength}{8+57*min(1,#3)}%
    \def\cellFill{resultsblue!\cellStrength}%
    \def\cellLabel{#3}%
    \ifdim #3pt>1pt
      \def\cellFill{budgetover}%
    \fi
  \fi
  \fill[\cellFill] ({#1-9.75},{#2-6}) rectangle ({#1+9.75},{#2+6});
  \node[font=\experimentLabelFont,text=black] at (#1,#2) {\cellLabel};
}

\newcommand{\budgetSweepPlot}{%
  \node[anchor=west,font=\cvprFigureFont] at (0,172) {(a) History-budget sensitivity of \oursfb};
  \node[anchor=west,font=\cvprFigureFont] at (0,152) {Quality change vs.\ full (pp)};
  \node[anchor=west,font=\cvprFigureFont] at (258,152) {Resource use (\texttimes{} full)};
  \foreach \tick in {-8,-4,0,4}
    \node[anchor=east,font=\experimentLabelFont] at (15,{65+5*\tick}) {\tick};
  \node[font=\experimentLabelFont] at (63.5,132) {AndroTMem-Bench};
  \foreach \offset/\task/\points in {
    19/{(F)}/{5/2.0/-1.5/5.8,21/1.5/-0.5/3.6,37/2.5/0.0/5.3},
    66/{(R)}/{5/-5.0/-8.9/-1.5,21/-3.5/-7.3/0.0,37/-1.5/-4.9/1.5},
    113/{MMLong\\Bench-Doc}/{5/-1.5/-6.0/2.8,21/0.5/-2.1/3.0,37/0.0/-1.5/1.5},
    160/{LongDoc\\URL}/{5/-1.1/-3.2/0.8,21/-0.5/-1.5/0.0,37/0.0/0.0/0.0},
    207/{XL-Doc\\Bench}/{5/-2.5/-5.5/0.5,21/-1.5/-3.4/0.0,37/-0.5/-1.6/0.0}%
  } {
    \node[align=center,font=\experimentLabelFont] at ({\offset+21},113) {\task};
    \begin{scope}[shift={(\offset,65)},y=5pt]
      \foreach \tick in {-8,-4,4}
        \draw[experiment grid] (0,\tick) -- (42,\tick);
      \draw[experiment reference] (0,0) -- (42,0);
      \foreach \pos/\gain/\lo/\hi [
        count=\index,
        remember=\pos as \previousPos (initially 5),
        remember=\gain as \previousGain (initially 0)
      ] in \points {
        \ifnum\index>1
          \draw[resultsblue,line width=.8pt] (\previousPos,\previousGain) -- (\pos,\gain);
        \fi
        \draw[resultsblue,line width=.85pt]
          ({\pos-2},\lo) -- ({\pos+2},\lo)
          (\pos,\lo) -- (\pos,\hi)
          ({\pos-2},\hi) -- ({\pos+2},\hi);
        \ifcase\index\or
          \resultmark{budget four}{\pos}{\gain}
        \or
          \resultmark{budget eight}{\pos}{\gain}
        \or
          \resultmark{budget sixteen}{\pos}{\gain}
        \fi
      }
    \end{scope}
  }
  \node[anchor=west] at (19,7) {Budget:};
  \foreach \pos/\style/\budget in {62/budget four/4K,113/budget eight/8K,164/budget sixteen/16K} {
    \resultmark{\style}{\pos}{7}
    \node[anchor=west] at ({\pos+7},7) {\budget};
  }
  \foreach \start/\budget in {309/4K,375/8K,441/16K} {
    \node[font=\experimentLabelFont] at ({\start+22},129) {\budget};
    \foreach \dx/\metric in {0/\textit{U},22/KV,44/Time}
      \node[font=\experimentLabelFont] at ({\start+\dx},110) {\metric};
  }
  \foreach \row/\task in {85/{AndroTMem-\\Bench},60/{MMLong\\Bench-Doc},35/{LongDoc\\URL},10/{XL-Doc\\Bench}}
    \node[anchor=east,align=right,font=\experimentLabelFont] at (297,\row) {\task};
  \foreach \start/\row/\uncached/\kv/\elapsed in {
    309/85/0.09/0.36/0.06,
    375/85/0.14/0.97/0.13,
    441/85/0.09/0.79/0.08,
    309/60/0.32/na/0.26,
    375/60/0.31/0.73/0.39,
    441/60/0.30/0.50/0.30,
    309/35/1.21/na/0.73,
    375/35/1.23/0.80/0.97,
    441/35/1.11/na/0.72,
    309/10/0.46/0.36/0.35,
    375/10/0.39/0.82/0.48,
    441/10/0.33/0.53/0.35%
  } {
    \budgetResourceCell{\start}{\row}{\uncached}
    \budgetResourceCell{\start+22}{\row}{\kv}
    \budgetResourceCell{\start+44}{\row}{\elapsed}
  }
}

\newcommand{\plotCompactDataset}[5]{
  \def\noInterval{na}%
  \foreach \idx/\gain/\lo/\hi/\elapsed/\kv in {#4} {
    \pgfmathsetmacro{\row}{141-14*\idx+(#1)}
    \begin{scope}[compact quality axis]
      \ifx\lo\noInterval
        \resultmark{#3 estimate}{\gain}{\row}
      \else
        \resultinterval{\lo}{\hi}{\row}{#2}
        \resultmark{#3 point}{\gain}{\row}
      \fi
    \end{scope}
    \begin{scope}[compact time axis]
      \resultmark{#3 point}{\elapsed}{\row}
    \end{scope}
    \begin{scope}[compact kv axis]
      \resultmark{#3 point}{\kv}{\row}
    \end{scope}
  }
  \begin{scope}[compact contrast axis]
    \foreach \idx/\gain/\lo/\hi in {#5} {
      \pgfmathsetmacro{\row}{141-21.5*\idx+(#1)}
      \resultinterval{\lo}{\hi}{\row}{#2}
      \resultmark{#3 point}{\gain}{\row}
    }
  \end{scope}
}

\newcommand{\compactMemoryPlot}{%
  \node[anchor=west,font=\cvprFigureFont] at (0,183) {(b) Compact visual memory and zero-shot transfer};
  \node[anchor=west,font=\cvprFigureFont] at (0,166) {Quality change vs.\ full history (points)};
  \node[font=\cvprFigureFont] at (245,166) {Serving cost (\texttimes{} full)};
  \node[font=\experimentLabelFont] at (220,155) {Time};
  \node[font=\experimentLabelFont] at (273,155) {Resident KV};
  \node[anchor=west,font=\cvprFigureFont] at (310,166) {Paired component contrasts};

  \fill[ink!6,rounded corners=1pt] (0,22) rectangle (294,36);
  \foreach \method [count=\idx from 0] in {
    Full native,k16,k16R,BM25,ColQwen2,Learned,Oracle (gold page),
    Learned + k16R,ColQwen2 + k16R%
  } {
    \pgfmathsetmacro{\row}{141-14*\idx}
    \node[anchor=west] at (0,\row) {\method};
    \draw[ink!9,line width=.35pt] (76,{\row-7}) -- (294,{\row-7});
  }
  \foreach \contrast [count=\idx from 0] in {
    {k16R \textminus{} k16},
    {Learned \textminus{} BM25},
    {Learned \textminus{} ColQwen2},
    {ColQwen2 \textminus{} BM25},
    {(Learned + k16R)\\\textminus{} Learned},
    {(ColQwen2 + k16R)\\\textminus{} (Learned + k16R)}%
  } {
    \node[anchor=east,align=right,font=\experimentLabelFont] at (395,{141-21.5*\idx}) {\contrast};
  }
  \begin{scope}[compact quality axis]
    \resultaxis{-12}{9}{21}{149}{0}{-10,-5,0,5}
  \end{scope}
  \begin{scope}[compact time axis]
    \resultaxis{0.6}{1.4}{21}{149}{1}{0.6,1.0,1.4}
  \end{scope}
  \begin{scope}[compact kv axis]
    \resultaxis{0.2}{1.05}{21}{149}{1}{0.2,0.6,1.0}
  \end{scope}
  \begin{scope}[compact contrast axis]
    \resultaxis{-2}{6.5}{21}{149}{0}{-2,0,2,4,6}
  \end{scope}

  \plotCompactDataset{3.25}{resultsblue}{score}{%
    0/0/na/na/1.00/1.00,
    1/-9.57/-11.45/-7.76/0.85/0.25,
    2/-6.29/-8.25/-4.40/0.88/0.25,
    3/-1.35/-2.81/0.05/1.10/0.30,
    4/+1.89/0.63/3.21/1.23/0.30,
    5/+1.55/0.28/2.86/1.32/0.30,
    7/+6.24/4.62/7.89/1.32/0.30,
    8/+6.82/5.21/8.51/1.26/0.30%
  }{%
    0/3.29/1.90/4.69,
    1/2.90/1.77/4.02,
    2/-0.34/-1.21/0.52,
    4/4.69/3.41/5.98,
    5/0.58/-0.37/1.51%
  }%
  \plotCompactDataset{-3.25}{resultsorange}{transfer}{%
    0/0/na/na/1.00/1.00,
    1/+0.29/-1.39/1.96/0.65/0.40,
    2/+2.22/0.26/4.27/0.65/0.40,
    3/+1.59/0.19/3.00/0.75/0.42,
    4/+2.01/0.55/3.48/0.85/0.42,
    5/+1.39/0.02/2.78/1.04/0.42,
    6/+2.49/1.18/3.86/0.83/0.43,
    7/+5.36/3.51/7.39/1.04/0.42,
    8/+6.64/4.67/8.79/0.85/0.42%
  }{%
    0/1.93/0.28/3.69,
    1/-0.20/-1.06/0.68,
    3/0.43/-0.37/1.26,
    4/3.97/2.27/5.76%
  }%
  \resultmark{score point}{92}{0}
  \node[anchor=west,text=resultsblue] at (99,0) {SlideVQA (EM, pp)};
  \resultmark{transfer point}{193}{0}
  \node[anchor=west,text=resultsorange] at (200,0) {LongDocURL (Score points)};
  \resultmark{score estimate}{327}{0}
  \node[anchor=west] at (334,0) {Full-history reference};
}

\newcommand{\experimentResultsPlot}{%
  \begin{tikzpicture}[
    experiment plot,
    yscale=0.92
  ]
    \begin{scope}[yshift=196pt]
      \budgetSweepPlot
    \end{scope}

    \draw[experiment grid]
      (0,194) -- (495,194);

    \compactMemoryPlot
  \end{tikzpicture}%
}

We evaluate \ours\ from three perspectives: its overall quality--efficiency trade-off, the contributions of individual memory-management mechanisms, and their behavior throughout a long-horizon task.

\noindent\textbf{Experimental setup.}
We evaluate cross-screen memory dependencies on AndroTMem-Bench and visually grounded document tasks on MMLongBench-Doc, LongDocURL, and XL-DocBench~\cite{androtmem,mmlongbenchdoc,longdocurl,xldocbench}. Cross-task evaluations use 200 development items per benchmark. Our readers include Qwen3-VL-8B/32B, InternVL3.5-8B, Gemma-3-12B-it, and GLM-4.6V-Flash~\cite{qwen3vl,internvl35_8b_modelcard,gemma3_12b_modelcard,glm46v_flash_modelcard}. AndroTMem-Bench uses recorded-screen replay, with first-\textsc{finish} as the primary completion metric; it is not a live closed-loop evaluation. We report task quality, historical memory tokens, resident KV-cache occupancy, uncached input tokens, and end-to-end execution time. Runtime includes representation preparation, controller operations, data transfers, tools, and reader calls. The broad cross-reader evaluation uses \oursfb{}, our unadapted-reader fixed-batch controller; learned-controller and visual-adaptation results are evaluated separately under their stated configurations. Additional implementation details and statistical protocols are provided in the supplement.

\begin{table*}[!t]
\centering
\caption{
{Cross-reader quality and efficiency of \oursfb.}
Each arm uses 200 development items and an 8K text ladder against image-only full history (not Full+T).
KV denotes the measured resident server-pool peak ratio;
Time denotes the paired-task total ratio relative to Full.
}
\vspace{-3mm}
\label{tab:main}
\scriptsize
\renewcommand{\arraystretch}{0.84}
\setlength{\tabcolsep}{2.1pt}

\begin{tabular*}{\linewidth}{@{\extracolsep{\fill}}llrrrr@{}}
\toprule
\rowcolor{tblHeader}
\textbf{Reader}
& \textbf{Benchmark}
& \textbf{Full (\%)}
& \textcolor{tblAccent}{\textbf{\oursfb{} (\%)$\uparrow$}}
& \textbf{KV$\downarrow$}
& \textbf{Time$\downarrow$} \\
\midrule

\multirow{4}{*}{\textbf{Qwen3-VL-8B}}
& AndroTMem-Bench
& 7.5\stddev{1.9}
& \methodcell{9.0\stddev{2.0}}
& \savecell{0.97} & \strongsavecell{0.13} \\

& MMLongBench-Doc
& 39.0\stddev{3.4}
& \methodcell{39.5\stddev{3.5}}
& \strongsavecell{0.73} & \strongsavecell{0.39} \\

& LongDocURL
& 40.2\stddev{3.4}
& \methodcell{39.6\stddev{3.4}}
& \savecell{0.80} & \savecell{0.97} \\

& XL-DocBench
& 24.0\stddev{3.0}
& \methodcell{22.5\stddev{2.9}}
& \savecell{0.82} & \strongsavecell{0.48} \\

\midrule

\multirow{4}{*}{\textbf{Qwen3-VL-32B}}
& AndroTMem-Bench
& 4.5\stddev{1.5}
& \methodcell{9.0\stddev{2.1}}
& \strongsavecell{0.43} & \strongsavecell{0.52} \\

& MMLongBench-Doc
& 42.8\stddev{3.5}
& \methodcell{42.3\stddev{3.5}}
& \strongsavecell{0.56} & \savecell{0.95} \\

& LongDocURL
& 48.8\stddev{3.4}
& \methodcell{48.3\stddev{3.4}}
& \strongsavecell{0.77} & \overcell{1.04} \\

& XL-DocBench
& 24.0\stddev{3.0}
& \methodcell{23.0\stddev{3.0}}
& \strongsavecell{0.66} & \savecell{0.96} \\

\midrule

\multirow{4}{*}{\textbf{InternVL3.5-8B}}
& AndroTMem-Bench
& 1.0\stddev{0.7}
& \methodcell{1.0\stddev{0.7}}
& \strongsavecell{0.65} & \strongsavecell{0.67} \\

& MMLongBench-Doc
& 31.2\stddev{3.3}
& \methodcell{33.1\stddev{3.3}}
& \strongsavecell{0.68} & \savecell{0.99} \\

& LongDocURL
& 37.9\stddev{3.4}
& \methodcell{38.4\stddev{3.4}}
& \strongsavecell{0.75} & \savecell{0.94} \\

& XL-DocBench
& 21.0\stddev{2.8}
& \methodcell{20.0\stddev{2.8}}
& \strongsavecell{0.72} & \savecell{0.97} \\

\midrule

\multirow{4}{*}{\textbf{Gemma-3-12B-it}}
& AndroTMem-Bench
& 0.5\stddev{0.5}
& \methodcell{0.5\stddev{0.5}}
& \savecell{0.95} & \savecell{0.93} \\

& MMLongBench-Doc
& 24.6\stddev{3.1}
& \methodcell{25.1\stddev{3.1}}
& \savecell{0.97} & 1.00 \\

& LongDocURL
& 22.1\stddev{2.9}
& \methodcell{24.4\stddev{3.0}}
& 0.95 & \overcell{1.04} \\

& XL-DocBench
& 18.5\stddev{2.7}
& \methodcell{17.5\stddev{2.7}}
& \savecell{0.98} & \overcell{1.02} \\

\midrule

\multirow{3}{*}{\textbf{GLM-4.6V-Flash}}
& MMLongBench-Doc
& 33.8\stddev{3.3}
& \methodcell{33.8\stddev{3.3}}
& \strongsavecell{0.54} & \savecell{0.88} \\

& LongDocURL
& 22.9\stddev{2.9}
& \methodcell{22.9\stddev{2.9}}
& \savecell{0.89} & \overcell{1.01} \\

& XL-DocBench
& 15.5\stddev{2.5}
& \methodcell{16.0\stddev{2.6}}
& \savecell{0.85} & \savecell{0.96} \\

\bottomrule
\end{tabular*}

\vspace{0.5mm}
{\raggedright\tiny
\textit{\textbf{Note:}}
All settings use an 8K text ladder.
AndroTMem-Bench uses first-\textsc{finish} G2.
Gemma does not trigger compression; GLM has document rows only.
KV is measured resident server-pool peak rather than active-KV
or analytic prompt-KV.
Blue highlights \oursfb{} quality;
green indicates resource savings, with bold values marking
reductions exceeding 20\%;
red indicates increased resource usage.
$\uparrow$/$\downarrow$ indicate higher/lower is better.
\par}
\vspace{-3mm}
\end{table*}

\begin{table*}[!t]
\centering
\caption{
{External baselines and \oursfb controls.}
Quality--memory trade-offs on Qwen3-VL-8B across four benchmarks.
}
\vspace{-3mm}
\label{tab:comparators:main}
\scriptsize
\renewcommand{\arraystretch}{0.84}
\setlength{\tabcolsep}{2.1pt}

\begin{tabular*}{\linewidth}{@{\extracolsep{\fill}}lrrrrrrrr@{}}
\toprule
& \multicolumn{2}{c}{\textbf{AndroTMem-Bench}}
& \multicolumn{2}{c}{\textbf{MMLongBench-Doc}}
& \multicolumn{2}{c}{\textbf{LongDocURL}}
& \multicolumn{2}{c}{\textbf{XL-DocBench}} \\
\cmidrule(lr){2-3}
\cmidrule(lr){4-5}
\cmidrule(lr){6-7}
\cmidrule(l){8-9}
\textbf{Method}
& \textbf{Q$\uparrow$} & \textbf{Mem$\downarrow$}
& \textbf{Q$\uparrow$} & \textbf{Mem$\downarrow$}
& \textbf{Q$\uparrow$} & \textbf{Mem$\downarrow$}
& \textbf{Q$\uparrow$} & \textbf{Mem$\downarrow$} \\
\midrule

Full history
& 7.5\stddev{1.9} & 16{,}810
& 39.0\stddev{3.4} & 5{,}944
& 40.2\stddev{3.4} & 2{,}809
& 24.0\stddev{3.0} & 5{,}355 \\

\rowcolor{tradeoffPurple}
\textbf{\oursfb}
& \textbf{9.0}\stddev{2.0} & \textbf{4{,}795}
& \textbf{39.5}\stddev{3.5} & \textbf{2{,}989}
& \textbf{39.6}\stddev{3.4} & \textbf{1{,}977}
& \textbf{22.5}\stddev{2.9} & \textbf{3{,}272} \\

\rowcolor{tradeoffPurple!40}
\quad \textit{vs. Full}
& \textit{+1.5} & \textit{--71.5\%}
& \textit{+0.5} & \textit{--49.7\%}
& \textit{--0.6} & \textit{--29.6\%}
& \textit{--1.5} & \textit{--38.9\%} \\

\midrule
\multicolumn{9}{@{}l}{\textit{External baselines (reproduced)}} \\

TRACE~\cite{trace}
& 3.0\stddev{1.2} & 1{,}522
& 33.0\stddev{3.3} & 970
& 24.1\stddev{3.0} & 496
& 18.5\stddev{2.7} & 791 \\

CADOC~\cite{cadoc}
& 4.5\stddev{1.5} & 17{,}667
& 40.6\stddev{3.4} & 6{,}095
& 40.1\stddev{3.4} & 3{,}611
& 23.5\stddev{3.0} & 4{,}054 \\

Self-GC~\cite{selfgc}
& 7.5\stddev{1.9} & 16{,}870
& 39.0\stddev{3.5} & 6{,}074
& 39.5\stddev{3.4} & 2{,}930
& 23.0\stddev{2.9} & 5{,}522 \\

\midrule
\multicolumn{9}{@{}l}{\textit{Mechanism controls (one component changed)}} \\

FIFO (oldest first)
& 10.0\stddev{2.1} & 5{,}020
& 39.0\stddev{3.4} & 3{,}007
& 39.7\stddev{3.4} & 1{,}893
& 23.5\stddev{3.0} & 3{,}247 \\

Thumbnail, value order
& 9.0\stddev{2.0} & 4{,}632
& 39.5\stddev{3.5} & 2{,}860
& 39.2\stddev{3.4} & 1{,}948
& 23.5\stddev{3.0} & 3{,}095 \\

Thumbnail, recency order
& 9.5\stddev{2.1} & 4{,}629
& 39.5\stddev{3.5} & 2{,}877
& 39.7\stddev{3.4} & 1{,}956
& 23.0\stddev{3.0} & 3{,}121 \\

\oursfb\ + ledger commit
& 9.5\stddev{2.1} & 4{,}652
& 39.5\stddev{3.5} & 2{,}693
& 39.6\stddev{3.4} & 1{,}992
& 22.5\stddev{2.9} & 3{,}266 \\

\oursfb\ + relevance image retirement
& 9.0\stddev{2.0} & 4{,}596
& 40.1\stddev{3.5} & 2{,}652
& 39.7\stddev{3.4} & 1{,}919
& 24.5\stddev{3.0} & 3{,}080 \\

\oursfb\ + rehearsal gate
& 6.5\stddev{1.8} & 4{,}045
& 38.2\stddev{3.4} & 1{,}670
& 39.6\stddev{3.4} & 1{,}995
& 23.5\stddev{3.0} & 3{,}121 \\

\bottomrule
\end{tabular*}

\vspace{0.5mm}
{\raggedright\tiny
\textit{\textbf{Note:}}
Each setting uses 200 development items and an 8K budget.
Q denotes first-\textsc{finish} TCR on AndroTMem-Bench (G2)
and task score on documents;
Mem denotes historical payload tokens/call, not KV bytes.
The shaded rows highlight \oursfb{} and its changes relative
to Full history: absolute percentage-point changes for Q and
relative percentage changes for Mem.
CADOC and Self-GC do not reduce history images in these reproductions.
$\uparrow$/$\downarrow$ indicate higher/lower is better.
\par}
\vspace{-4mm}
\end{table*}

\subsection{Overall Quality--Efficiency Trade-off}
\label{sec:exp:main}

We first examine whether multimodal memory management can reduce execution costs while preserving downstream task performance across different tasks and models.
\noindent\textbf{Quality and serving efficiency.}
As shown in \cref{tab:main}, on AndroTMem-Bench with Qwen3-VL-8B, \oursfb\ achieves $9.0\%$ first-\textsc{finish} completion compared with $7.5\%$ for full history, while reducing uncached computation to $0.14\times$ and execution time to $0.13\times$ that of full history. On MMLongBench-Doc, accuracy changes from $39.0\%$ to $39.5\%$, with $0.73\times$ resident KV and $0.39\times$ execution time. Similar reductions in resource usage are observed across several other readers and document tasks, with their magnitude varying with the workload and serving configuration.

\begin{figure*}[!t]
\centering
\experimentResultsPlot
\vspace{-2mm}
\caption{
{History budgets and compact visual memory.}
(a) Quality--efficiency trade-offs across history budgets. F/R denote first-\textsc{finish}/replay-to-end; $U$ and KV measure uncached tokens and resident cache. Gold marks costs above full history; dashes indicate missing data. Cross-budget comparisons may include between-job effects.
(b) SlideVQA and zero-shot LongDocURL. k16 uses OCR and 16 pooled tokens/page; k16R uses a trained compressor; selectors restore one native page. Shading marks the default, whiskers show paired 95\% CIs, and time includes retrieval.
}
\vspace{-5mm}
\label{fig:experiment-results}
\end{figure*}

\noindent\textbf{Comparison with existing memory strategies.}
We further compare against full history, reproduced external baselines, and alternative memory-management policies in \cref{tab:comparators:main}. On Qwen3-VL-8B, \oursfb\ reduces historical memory tokens by $71.5\%$, $49.7\%$, $29.6\%$, and $38.9\%$ across the four benchmarks, with task-quality changes of $+1.5$, $+0.5$, $-0.6$, and $-1.5$ points, respectively. TRACE retains fewer tokens but incurs substantially larger quality losses, whereas the reproduced CADOC and Self-GC variants retain considerably more historical context. 

\subsection{Component Ablations and Mechanism Analysis}
\label{sec:exp:ablation}
\label{sec:exp:integration}

We next examine how fidelity-adaptive representations, decision-aware memory allocation, and execution-aware rewriting contribute to the observed trade-offs. The comparisons isolate different aspects of the framework under their respective reader and controller configurations.

\noindent\textbf{Fidelity-adaptive visual memory.}
We first compare historical representation levels under a fixed Qwen3-VL-8B reader. On AndroTMem-Bench, the 8K text-based controller achieves $9.0\%$ first-\textsc{finish} completion, while introducing pooled visual levels yields $8.5\%$. The pooled setting reduces resident KV from $0.97\times$ to $0.71\times$ full history, but increases execution time from $0.13\times$ to $0.30\times$, reflecting additional representation-processing costs. We further examine compression-conditioned vision adaptation under matched compressed histories. Mixed-history adaptation reduces reference-action NLL from $0.437$ for the original reader to $0.277$, but does not improve GUI completion. These results distinguish the quality of compressed representations from their downstream task utility and serving cost.

\noindent\textbf{Decision-aware memory allocation.}
We compare different strategies for selecting historical evidence, including FIFO, value ordering, recency ordering, and relevance-based retirement. Their quality--memory trade-offs vary across tasks. For example, on AndroTMem-Bench, FIFO achieves $10.0\%$ completion with $5{,}020$ memory tokens per call, compared with $9.0\%$ and $4{,}795$ for \oursfb. On MMLongBench-Doc, relevance-based retirement achieves $40.1\%$ with $2{,}652$ tokens, compared with $39.5\%$ and $2{,}989$ for \oursfb. These differences indicate that no single heuristic consistently dominates, motivating the use of context-dependent replacement-loss estimates when constructing complete memory plans.

\noindent\textbf{Joint fidelity and rewrite planning.}
We then examine the coupling between representation selection and rewrite scope. Under the matched unadapted-reader comparison on AndroTMem-Bench, Learned Joint reduces historical tokens from $4{,}740$ to $2{,}387$ per call and uncached work from $57.2$K to $37.8$K tokens per task relative to serial planning. Both achieve $8.5\%$ first-\textsc{finish} completion. This comparison isolates the additional efficiency achieved by searching over fidelity assignments and rewrite boundaries together, rather than fixing the representation assignment before the final update decision.

\begin{figure*}[t]
  \centering
  \includegraphics[width=\linewidth]{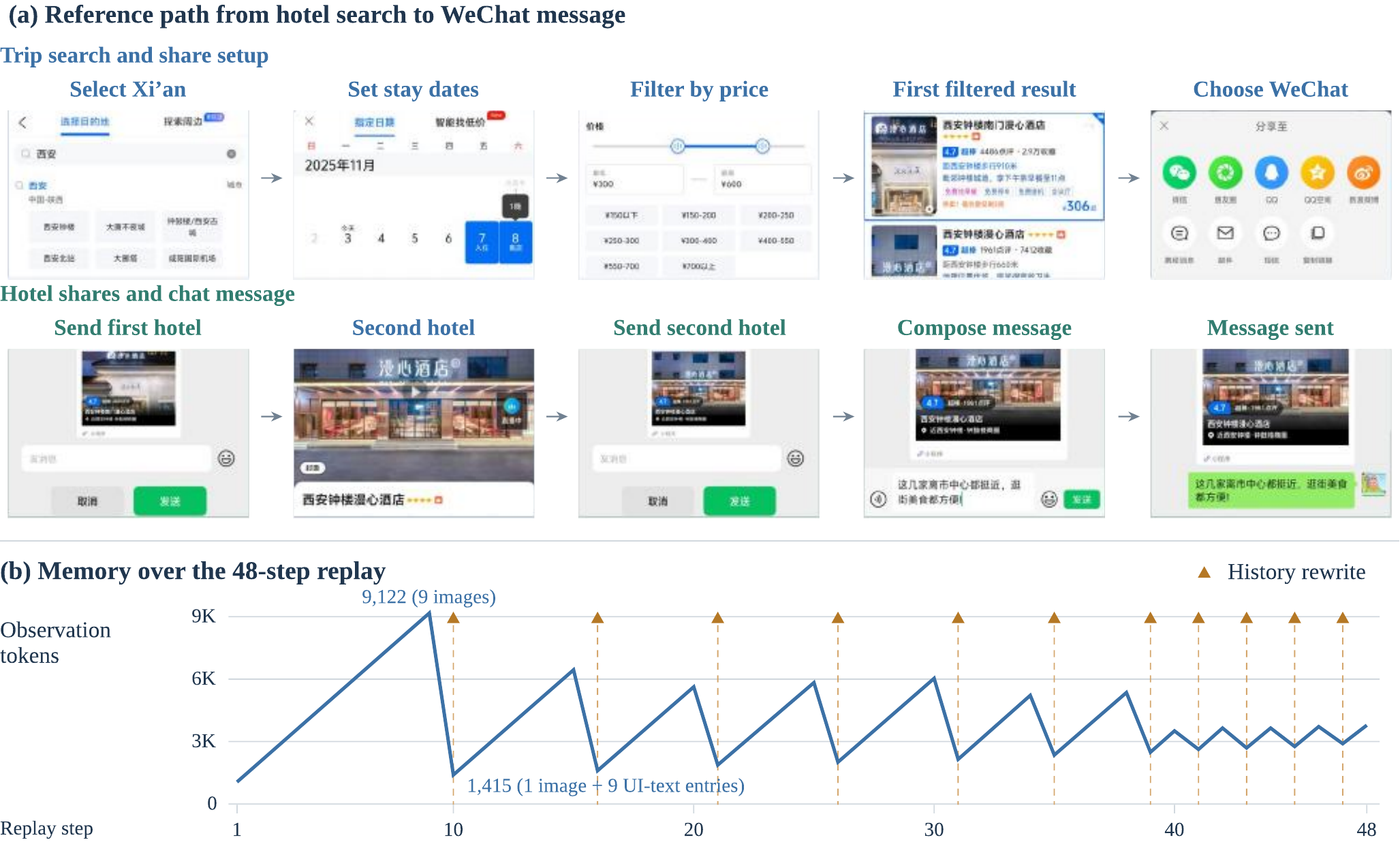}
\caption{
{Selected AndroTMem-Bench case.}
(a) Reference screenshots illustrating a 48-step hotel-search and WeChat-sharing workflow.
(b) Retained-observation and current-screen tokens throughout the replay under \learnedjoint{} (8K history budget); gold markers indicate history rewrites.
The full trajectory is provided in \cref{fig:supp:case:screens1,fig:supp:case:screens2,fig:supp:case:screens3}.}
\vspace{-5mm}
\label{fig:androtmem-case}
\end{figure*}

\noindent\textbf{Memory budgets and execution costs.}
We further examine how compression budgets affect the balance between evidence preservation and resource use.

In \cref{fig:experiment-results}(a), reducing the \oursfb\ history budget to 4K decreases document quality by approximately $1.1$--$2.5$ points relative to full history, whereas the 16K settings remain within $0.5$ points. However, resource costs do not always vary monotonically with retained history size. On LongDocURL, for example, the 8K controller reduces historical memory by $29.6\%$ but requires $1.23\times$ uncached input work relative to full history. This illustrates why execution-aware memory management must account for cache reconstruction rather than retained tokens alone. The 4K/16K and 8K budget experiments were executed in different jobs, so their measured runtime and resident-KV ratios are not interpreted as a controlled cross-budget performance frontier.

\noindent\textbf{Trained compact visual memory.}
With the reader frozen, we additionally train a residual compressor (k16R) for the 16 pooled tokens of each retired page and restore one retired page at query time (\cref{fig:experiment-results}(b), \cref{tab:tr-svqa,tab:tr-ldu}).
On SlideVQA~\cite{slidevqa}, the ColQwen2-plus-k16R configuration achieves $59.9\%$ exact match versus $53.1\%$ for full visual history, using $0.30\times$ resident KV but $1.26\times$ end-to-end time. Without retraining, it scores $34.8$ versus $28.1$ on the LongDocURL Figure/Table subset, with $0.42\times$ resident KV and $0.85\times$ time. Unlike the untrained pooled levels, a compact tier trained for task utility helps once one native page is restored, though its KV savings do not always shorten runtime.

\subsection{Case Analysis}
\label{sec:exp:case}

To illustrate how memory representations and rewrite decisions evolve over a long-horizon task, we examine a 48-step AndroTMem-Bench replay involving hotel search in Ctrip and subsequent sharing through WeChat, as shown in \cref{fig:androtmem-case}.

\noindent\textbf{Adaptive evidence retention.}
The task requires the agent to maintain earlier search constraints, including the destination, dates, price range, and landmark, before sharing selected hotels with a specified contact. These dependencies span multiple screens and later actions. At step 9, the Learned Joint controller retains nine native screenshots totaling $9{,}122$ observation tokens. At its first rewrite, the history is reduced to $1{,}415$ tokens, retaining the current visual observation alongside nine UI-text entries. Earlier information remains represented in the ordered history without requiring all screenshots to stay at native fidelity.

\noindent\textbf{Cache-aware memory updates.}
Across the 48-step replay, Learned Joint performs 11 history rewrites, consolidating representation changes while preserving the surrounding interaction sequence. The full-history reader first emits \textsc{finish} at step 34 and is scored incomplete, whereas Learned Joint and the matched serial controller continue to step 48 and satisfy the first-\textsc{finish} completion criterion. The case illustrates how selective evidence retention and periodic history rewriting can substantially reduce the retained visual context during extended interaction. Because the benchmark replays recorded screens, these observations characterize memory-management behavior rather than causal success in a live environment. Detailed predictions and memory states are provided in \cref{tab:supp:case:summary,tab:supp:case:steps1,tab:supp:case:steps2}.

\section{Conclusion}
\label{sec:conclusion}

We introduced \ours, a framework for efficient multimodal agent memory that integrates decision-aware evidence selection, adaptive visual fidelity, and execution-aware history management. By combining compression-conditioned visual adaptation, joint fidelity and rewrite planning, and cache-aware in-place execution, \ours\ balances historical evidence preservation with practical serving costs. Across GUI and document benchmarks, our fixed-batch variant achieves favorable quality--efficiency trade-offs. On AndroTMem-Bench, it reduces execution time to $0.13\times$ full history while improving first-\textsc{finish} completion from $7.5\%$ to $9.0\%$. Joint planning further reduces historical memory and uncached computation relative to serial control while maintaining comparable task performance. 

\subsection*{Reproducibility Statement}

Sections~\ref{sec:method} and~\ref{sec:exp} describe the multimodal memory representations, compression-conditioned visual adaptation, loss-guided planning, cache-aware execution, and evaluation protocols. The supplementary material provides implementation details, model and training configurations, memory budgets, controller parameters, baseline reproductions, and additional ablations. We document dataset splits, evaluation metrics, stopping rules, and serving configurations, including KV-cache measurements and end-to-end runtime accounting. Experiments using different reader checkpoints, representation interfaces, or controller versions are reported separately to avoid conflating their effects.



\subsection*{Ethics Statement}

Our experiments use publicly available GUI and document benchmarks and do not collect new private user interactions or involve human-subject studies. GUI evaluations rely on recorded interaction trajectories rather than actions executed in live user environments. As benchmark screenshots and documents may contain sensitive or copyrighted material, any released artifacts should respect source licenses, redistribution restrictions, and privacy requirements. We encourage the use of sandboxed environments and appropriate safeguards when extending memory-efficient agents to real-world applications.

\FloatBarrier
{
  \small\linespread{0.98}\selectfont
  \setlength{\bibsep}{0pt}
  \bibliographystyle{ieeenat_fullname}
  \bibliography{main}
}

\startSupplementaryMaterial
\renewcommand{\floatpagefraction}{0.65}
\renewcommand{\dblfloatpagefraction}{0.65}

\section{Limitations}

Our GUI evaluations rely on recorded-screen replay rather than live closed-loop interaction, limiting conclusions about robustness to dynamically changing environments and agent-induced errors. Although \ours\ demonstrates substantial efficiency gains, absolute GUI completion rates remain low, and improvements in compressed-state reference loss do not consistently translate into better task performance. The combined benefits of visual adaptation and joint planning also require further validation under matched configurations. Moreover, realized KV-cache savings and runtime depend on serving infrastructure, cache residency, and workload characteristics, while aggressive compression may discard visual evidence needed by later decisions. Future work should investigate more adaptive memory policies and evaluate their effectiveness in longer, interactive multimodal tasks.

\section{Additional experimental results}
\label{sec:supp:experiment-tables}

Throughout this supplement, \oursfb{} denotes the heuristic fixed-batch variant evaluated with unadapted readers.
This section provides the full numerical results supporting the main-paper tables and budget and compact-memory plots.

\subsection{Cross-task quality and resource measurements}
\label{sec:supp:arms}

Every Qwen3-VL-8B \oursfb row of \cref{tab:main} is one of three arms run on the same 200 development items with the same vLLM server configuration (one L40S, 0.84 GPU-memory fraction, batch-invariant kernels). The reported KV figure is the resident server pool at the task peak rather than the active-block union. \Cref{tab:supp:qwen:arms} lists the full-history reference, the \oursfb 8K text ladder, and the same ladder with pooled visual levels, with paired intervals and the three resource ratios.

\begin{table*}[!tp]
  \centering
  \caption{\textbf{Per-arm ledger behind the Qwen3-VL-8B rows of \cref{tab:main}.} 200 development items per benchmark, one L40S, identical serving configuration within a benchmark. Arms: image-only full history; the \oursfb\ 8K ladder (image\,$\to$\,text\,$\to$\,placeholder, in-place rewrites, kept crops for documents); the same ladder with pooled visual levels sent through the embedding interface. Quality on AndroTMem-Bench (G2) is first-\textsc{finish} TCR (F) or replay-to-end TCR (R) on the same rollouts. For document benchmarks it is accuracy with the proxy extractor; all in percent with the bootstrap standard deviation over the 200 items (10{,}000 resamples). $\Delta$ is the paired difference in percentage points against the full-history arm with a 95\% cluster-bootstrap interval and discordant items (wins/losses). KV (resident pool at task peak), $U$ (uncached prompt tokens), and Time (task wall-clock) are totals relative to the full arm; AndroTMem-Bench ratios are truncated at the first \textsc{finish} and therefore listed once per rollout. Pooled = items in which at least one history image was served at a pooled level.}
  \label{tab:supp:qwen:arms}
  \footnotesize
  \setlength{\tabcolsep}{3.5pt}
  \renewcommand{\arraystretch}{1.05}
  \begin{tabularx}{\textwidth}{@{}lXccccccc@{}}
    \toprule
    Benchmark & History arm & Quality & $\Delta$ [95\% CI] & disc. & KV & $U$ & Time & Pooled \\
    \midrule
    AndroTMem-Bench (F) & Full history & 7.5\stddev{1.9} & ref. & & 1.00 & 1.00 & 1.00 & 0 \\
     & 8K text ladder & 9.0\stddev{2.0} & $+1.5$ $[-0.5,+3.6]$ & 4/1 & 0.97 & 0.14 & 0.13 & 0 \\
     & 8K + pooled levels & 8.5\stddev{2.0} & $+1.0$ $[-1.5,+3.6]$ & 5/3 & 0.71 & 0.19 & 0.30 & 188 \\
    AndroTMem-Bench (R) & Full history & 17.5\stddev{2.7} & ref. & & \multicolumn{3}{c}{same rollouts as (F)} & \\
     & 8K text ladder & 14.0\stddev{2.5} & $-3.5$ $[-7.3,0.0]$ & 3/10 & & & & \\
     & 8K + pooled levels & 15.0\stddev{2.5} & $-2.5$ $[-6.1,+0.5]$ & 3/8 & & & & \\
    \midrule
    MMLongBench-Doc & Full history & 39.0\stddev{3.4} & ref. & & 1.00 & 1.00 & 1.00 & 0 \\
     & 8K text ladder & 39.5\stddev{3.5} & $+0.5$ $[-2.1,+3.0]$ & 4/3 & 0.73 & 0.31 & 0.39 & 0 \\
     & 8K + pooled levels & 38.0\stddev{3.4} & $-1.0$ $[-3.2,+1.0]$ & 1/3 & 0.63 & 0.32 & 0.51 & 42 \\
    \midrule
    LongDocURL & Full history & 40.2\stddev{3.4} & ref. & & 1.00 & 1.00 & 1.00 & 0 \\
     & 8K text ladder & 39.6\stddev{3.4} & $-0.5$ $[-1.5,0.0]$ & 0/2 & 0.80 & 1.23 & 0.97 & 0 \\
     & 8K + pooled levels & 39.6\stddev{3.4} & $-0.5$ $[-1.5,0.0]$ & 0/2 & 0.80 & 1.23 & 1.13 & 11 \\
    \midrule
    XL-DocBench & Full history & 24.0\stddev{3.0} & ref. & & 1.00 & 1.00 & 1.00 & 0 \\
     & 8K text ladder & 22.5\stddev{2.9} & $-1.5$ $[-3.4,0.0]$ & 0/3 & 0.82 & 0.39 & 0.48 & 0 \\
     & 8K + pooled levels & 22.5\stddev{2.9} & $-1.5$ $[-3.4,0.0]$ & 0/3 & 0.80 & 0.39 & 0.56 & 26 \\
    \bottomrule
  \end{tabularx}
  \par\smallskip
  \raggedright\footnotesize Pooled against the text ladder on AndroTMem-Bench (F) $-0.5$ $[-3.0,+2.0]$ (3/4), AndroTMem-Bench (R) $+1.0$ $[-1.9,+3.9]$ (5/3), MMLongBench-Doc $-1.5$ $[-3.7,+0.5]$ (1/4), LongDocURL $0.0$ (0/1), XL-DocBench $0.0$ (0/0). The LongDocURL KV ratio is computed on the 199 items with counter coverage in both arms.
\end{table*}

\subsection{Controller sensitivity}
\label{sec:exp:parameters}

\Cref{tab:parameters} reports one-factor sweeps around the fixed Learned Joint configuration on the same paired development items and hardware.
The boundary and beam sweeps record search quality together with controller overhead.
Compact grids use attainable retained fractions with aligned visual streams.
No parameter is selected separately for an individual test task.

\begin{table*}[!tp]
  \centering
  \caption{\textbf{Learned-controller sensitivity.} One parameter changes while the others remain fixed (Qwen3-VL-8B, 200 AndroTMem-Bench development episodes). Quality is first-\textsc{finish} TCR in percent with bootstrap standard deviation (10{,}000 resamples), task p50 is the median whole-task time in seconds, and controller cost is milliseconds per call. The fixed configuration uses $K=4$, $M=8$, $W=16$, 64-native-position bins, and compact fraction $1$; its readouts are $8.5$ / $110$ / $197$. Full-history TCR is $7.5$.}
  \label{tab:parameters}
  \setlength{\tabcolsep}{4pt}
  \renewcommand{\arraystretch}{1.12}
  \begin{tabularx}{\textwidth}{@{}p{.17\textwidth}X>{\centering\arraybackslash}p{.24\textwidth}>{\centering\arraybackslash}p{.17\textwidth}>{\centering\arraybackslash}p{.15\textwidth}@{}}
    \toprule
    Parameter & Values & Quality $\uparrow$ & Task p50 (s) $\downarrow$ & Controller ms $\downarrow$ \\
    \midrule
    $K$ & 1 / 2 / 4 / 8 & 8.0\stddev{2.0} / 8.5\stddev{2.0} / 8.5\stddev{2.0} / 7.0\stddev{1.8} & 110 / 110 / 110 / 121 & 202 / 201 / 197 / 198 \\
    Boundaries $M$ & 4 / 8 / 16 & 8.5\stddev{2.0} / 8.5\stddev{2.0} / 8.0\stddev{1.9} & 110 / 110 / 111 & 199 / 197 / 198 \\
    Beam width $W$ & 4 / 8 / 16 / 32 & 8.0\stddev{1.9} / 8.0\stddev{1.9} / 8.5\stddev{2.0} / 8.5\stddev{2.0} & 110 / 111 / 110 / 111 & 196 / 196 / 197 / 204 \\
    Cost-bin width & 32 / 64 / 128 native positions & 8.0\stddev{1.9} / 8.5\stddev{2.0} / 9.0\stddev{2.0} & 111 / 110 / 113 & 203 / 197 / 208 \\
    Compact fraction & $1/2$ / $1$ & 8.5\stddev{2.0} / 8.5\stddev{2.0} & 114 / 110 & 237 / 197 \\
    \bottomrule
  \end{tabularx}
\end{table*}

\subsection{Budget sensitivity}

\Cref{tab:supp:budget:sweep} gives the budget measurements underlying the main-paper plot.

\begin{table*}[!tp]
\centering
\caption{\textbf{Budget sensitivity of \oursfb} (Qwen3-VL-8B). The 8K arm ran with its full-history reference; 4K and 16K ran in a later job on another node, so cross-budget Time and resident-KV do \emph{not} form a controlled runtime frontier. $U$ counts uncached tokens. On AndroTMem-Bench (G2), F and R score the same rollouts at first-\textsc{finish} and replay-to-end.}
\label{tab:supp:budget:sweep}
\footnotesize
\setlength{\tabcolsep}{3.5pt}
\renewcommand{\arraystretch}{1.05}
\begin{tabularx}{\textwidth}{@{}lXccccccc@{}}
\toprule
Benchmark & $B$ & Quality & $\Delta$ [95\% CI] & disc. & KV & $U$ & Time & p50 (s) \\
\midrule
AndroTMem-Bench (F) & 4K & 9.5\stddev{2.1} & $+2.0$ $[-1.5,+5.8]$ & 9/5 & 0.36 & 0.09 & 0.06 & 110 \\
 & 8K & 9.0\stddev{2.0} & $+1.5$ $[-0.5,+3.6]$ & 4/1 & 0.97 & 0.14 & 0.13 & 233 \\
 & 16K & 10.0\stddev{2.1} & $+2.5$ $[0.0,+5.3]$ & 6/1 & 0.79 & 0.09 & 0.08 & 142 \\
AndroTMem-Bench (R) & 4K & 12.5\stddev{2.4} & $-5.0$ $[-8.9,-1.5]$ & 4/14 & \multicolumn{4}{c}{same rollouts as (F)} \\
 & 8K & 14.0\stddev{2.5} & $-3.5$ $[-7.3,0.0]$ & 3/10 & & & & \\
 & 16K & 16.0\stddev{2.6} & $-1.5$ $[-4.9,+1.5]$ & 4/7 & & & & \\
\midrule
MMLongBench-Doc & 4K & 37.5\stddev{3.4} & $-1.5$ $[-6.0,+2.8]$ & 9/12 & n.a. & 0.32 & 0.26 & 22 \\
 & 8K & 39.5\stddev{3.5} & $+0.5$ $[-2.1,+3.0]$ & 4/3 & 0.73 & 0.31 & 0.39 & 33 \\
 & 16K & 39.0\stddev{3.4} & $+0.0$ $[-1.5,+1.5]$ & 1/1 & 0.50 & 0.30 & 0.30 & 24 \\
\midrule
LongDocURL & 4K & 39.1\stddev{3.4} & $-1.1$ $[-3.2,+0.8]$ & 1/5 & n.a. & 1.21 & 0.73 & 13 \\
 & 8K & 39.6\stddev{3.4} & $-0.5$ $[-1.5,0.0]$ & 0/2 & 0.80 & 1.23 & 0.97 & 19 \\
 & 16K & 40.1\stddev{3.4} & $-0.0$ $[-0.0,+0.0]$ & 0/1 & n.a. & 1.11 & 0.72 & 15 \\
\midrule
XL-DocBench & 4K & 21.5\stddev{2.9} & $-2.5$ $[-5.5,+0.5]$ & 2/7 & 0.36 & 0.46 & 0.35 & 30 \\
 & 8K & 22.5\stddev{2.9} & $-1.5$ $[-3.4,0.0]$ & 0/3 & 0.82 & 0.39 & 0.48 & 43 \\
 & 16K & 23.5\stddev{3.0} & $-0.5$ $[-1.6,0.0]$ & 0/1 & 0.53 & 0.33 & 0.35 & 30 \\
\bottomrule
\end{tabularx}
\par\smallskip
\raggedright\footnotesize Full-history p50 seconds: AndroTMem-Bench 2011, MMLongBench-Doc 68, LongDocURL 20, XL-DocBench 79. Resident KV counts all blocks held by the server, including cached prefixes from earlier rewrites.
\end{table*}

\begin{table*}[!tp]
\centering
\caption{\textbf{Independent compact-visual study on SlideVQA} (397 decks, 2{,}068 questions; Qwen3-VL-8B; one A100 80\,GB, vLLM serving). EM is the mean $\pm$ bootstrap standard error. KV is resident server KV, $U$ counts uncached prompt tokens, and Time is end-to-end per question, including HF-side client work and page selection; definitions follow \cref{tab:main}. All ratios are relative to full (17.2K prompt tokens, 2.54\,GB resident KV, 3.61\,s per question); restoring native features also requires a CPU archive. $^{a}$Time includes the separate ColQwen2 process. $^{b}$Time includes the learned-1 selection pass. Interaction $=$ [(X + k16R) $-$ X] $-$ [k16R $-$ k16] for selector X.}
\label{tab:tr-svqa}
\small
\setlength{\tabcolsep}{3pt}
\begin{tabular}{@{}llrrrrrr@{}}
\toprule
Memory & Trained & EM (\%) & $\Delta$ vs. full [95\% CI] & KV & $U$ & Time & Gold NLL \\
\midrule
full (all native) & -- & 53.1\stddev{1.1} & -- & 1.00 & 1.00 & 1.00 & 2.55 \\
k16 (OCR + 16 tok/page) & -- & 43.5\stddev{1.1} & $-9.57$ $[-11.45, -7.76]$ & 0.25 & 0.25 & 0.85 & 3.10 \\
k16R & compressor & 46.8\stddev{1.1} & $-6.29$ $[-8.25, -4.40]$ & 0.25 & 0.25 & 0.88 & 0.95 \\
bm25-1 (k16 + BM25 restores 1 page) & -- & 51.7\stddev{1.1} & $-1.35$ $[-2.81, 0.05]$ & 0.30 & 0.29 & 1.10 & 2.77 \\
colqwen-1 (k16 + ColQwen2 restores 1 page)$^{a}$ & -- & 55.0\stddev{1.1} & $+1.89$ $[0.63, 3.21]$ & 0.30 & 0.29 & 1.23 & 2.60 \\
learned-1 (k16 + probe restores 1 page)$^{b}$ & selector & 54.6\stddev{1.1} & $+1.55$ $[0.28, 2.86]$ & 0.30 & 0.29 & 1.32 & 2.65 \\
\textbf{learned-1 + k16R}$^{b}$ & both & \textbf{59.3}\stddev{1.1} & $+6.24$ $[4.62, 7.89]$ & 0.30 & 0.29 & 1.32 & 0.75 \\
\textbf{colqwen-1 + k16R}$^{a}$ (default) & compressor & \textbf{59.9}\stddev{1.1} & $+6.82$ $[5.21, 8.51]$ & 0.30 & 0.29 & 1.26 & 0.73 \\
\midrule
\multicolumn{8}{@{}l}{\emph{Paired component contrasts} ($\Delta$EM, pp [95\% CI])} \\
\multicolumn{3}{@{}l}{k16R $-$ k16} & $+3.29$ $[1.90, 4.69]$ & & & & \\
\multicolumn{3}{@{}l}{learned-1 $-$ bm25-1} & $+2.90$ $[1.77, 4.02]$ & & & & \\
\multicolumn{3}{@{}l}{learned-1 $-$ colqwen-1} & $-0.34$ $[-1.21, 0.52]$ & & & & \\
\multicolumn{3}{@{}l}{(learned-1 + k16R) $-$ learned-1} & $+4.69$ $[3.41, 5.98]$ & & & & \\
\multicolumn{3}{@{}l}{(colqwen-1 + k16R) $-$ (learned-1 + k16R)} & $+0.58$ $[-0.37, 1.51]$ & & & & \\
\multicolumn{3}{@{}l}{Interaction (ColQwen2)} & $+1.64$ $[0.10, 3.15]$ & & & & \\
\multicolumn{3}{@{}l}{Interaction (learned-1)} & $+1.40$ $[-0.30, 3.05]$ & & & & \\
\bottomrule
\end{tabular}
\end{table*}

\begin{table*}[!tp]
\centering
\caption{\textbf{Zero-shot transfer of the independent compact-visual study to the LongDocURL Figure/Table subset} (397 windows, 1{,}167 questions, 264 documents). No retraining or prompt changes. We use static 30-page windows in place of the whole-PDF agent protocol in \cref{tab:main}. Score is the MMLongBench-Doc rule-based score ($\times$100); Score and EM are the mean $\pm$ bootstrap standard error. KV, $U$, and Time are defined as in \cref{tab:tr-svqa} and are relative to full (43.6K prompt tokens, 6.43\,GB resident KV, 11.46\,s per question); Time includes ColQwen2 and the learned-1 selection pass. Interaction as defined in \cref{tab:tr-svqa}.}
\label{tab:tr-ldu}
\small
\setlength{\tabcolsep}{4pt}
\begin{tabular}{@{}lrrrrrr@{}}
\toprule
Memory & Score & $\Delta$ vs. full [95\% CI] & EM (\%) & KV & $U$ & Time \\
\midrule
full & 28.1\stddev{1.3} & -- & 30.2\stddev{1.3} & 1.00 & 1.00 & 1.00 \\
k16 & 28.4\stddev{1.3} & $+0.29$ $[-1.39, 1.96]$ & 30.3\stddev{1.4} & 0.40 & 0.40 & 0.65 \\
k16R & 30.4\stddev{1.3} & $+2.22$ $[0.26, 4.27]$ & 32.9\stddev{1.4} & 0.40 & 0.40 & 0.65 \\
bm25-1 & 29.7\stddev{1.3} & $+1.59$ $[0.19, 3.00]$ & 32.0\stddev{1.4} & 0.42 & 0.42 & 0.75 \\
learned-1 & 29.5\stddev{1.3} & $+1.39$ $[0.02, 2.78]$ & 32.0\stddev{1.4} & 0.42 & 0.42 & 1.04 \\
colqwen-1 & 30.2\stddev{1.3} & $+2.01$ $[0.55, 3.48]$ & 32.3\stddev{1.4} & 0.42 & 0.42 & 0.85 \\
oracle-1 (gold page; upper bound) & 30.6\stddev{1.3} & $+2.49$ $[1.18, 3.86]$ & 33.8\stddev{1.4} & 0.43 & 0.43 & 0.83 \\
learned-1 + k16R & 33.5\stddev{1.4} & $+5.36$ $[3.51, 7.39]$ & 36.5\stddev{1.4} & 0.42 & 0.42 & 1.04 \\
\textbf{colqwen-1 + k16R} (default) & \textbf{34.8}\stddev{1.4} & $+6.64$ $[4.67, 8.79]$ & 37.6\stddev{1.4} & 0.42 & 0.42 & 0.85 \\
\midrule
\multicolumn{7}{@{}l}{\emph{Paired transfer contrasts} ($\Delta$Score [95\% CI])} \\
\multicolumn{2}{@{}l}{k16R $-$ k16} & $+1.93$ $[0.28, 3.69]$ & & & & \\
\multicolumn{2}{@{}l}{learned-1 $-$ bm25-1} & $-0.20$ $[-1.06, 0.68]$ & & & & \\
\multicolumn{2}{@{}l}{colqwen-1 $-$ bm25-1} & $+0.43$ $[-0.37, 1.26]$ & & & & \\
\multicolumn{2}{@{}l}{(learned-1 + k16R) $-$ learned-1} & $+3.97$ $[2.27, 5.76]$ & & & & \\
\multicolumn{2}{@{}l}{Interaction (ColQwen2)} & $+2.70$ $[1.07, 4.36]$ & & & & \\
\multicolumn{2}{@{}l}{Interaction (learned-1)} & $+2.05$ $[0.46, 3.61]$ & & & & \\
\bottomrule
\end{tabular}
\end{table*}

\subsection{Compact visual memory}
\label{sec:supp:compact-results}
This study keeps Qwen3-VL-8B and its vision tower frozen. Each page is encoded at about 1.0\,MP; the two most recent pages stay native, and every older (retired) page keeps its OCR text plus 16 average-pooled visual tokens (k16). k16R adds a 2-layer residual module ($\approx$29M parameters) through which these 16 tokens cross-attend once to the page's native features at retirement; it keeps the token count unchanged and is trained with KL to the full-history reader plus $0.25\cdot$CE on 1{,}062 SlideVQA training decks. At query time, one retired page is restored natively, selected by BM25 over OCR text, frozen ColQwen2, a learned MLP probe (learned-1), or the gold evidence page (oracle). SlideVQA test keeps questions whose evidence pages are all retired (397 decks, 2{,}068 questions); LongDocURL uses Figure/Table questions in 30-page windows without retraining. KV, $U$, and Time follow the main-text definitions, measured on one A100 with vLLM. \Cref{tab:tr-svqa,tab:tr-ldu} report the results.

\subsection{Controller overhead}

\Cref{tab:controller:overhead} reports the controller time for the main comparison and its mechanism controls.

\begin{table*}[!tp]
\centering
\caption{\textbf{Controller overhead} in milliseconds per call (same runs as \cref{tab:comparators:main}). The measured decision includes the planner, and rehearsal includes its additional calls.}
\label{tab:controller:overhead}
\footnotesize
\setlength{\tabcolsep}{3pt}
\begin{tabularx}{\textwidth}{@{}>{\raggedright\arraybackslash}Xl*{4}{c}@{}}
\toprule
& & \multicolumn{4}{c}{Controller time / call (ms)} \\
\cmidrule(l){3-6}
Method & Trained & AndroTMem-Bench & MMLongBench-Doc & LongDocURL & XL-DocBench \\
\midrule
Full history & none & 0 & 0 & 0 & 0 \\
\oursfb & none & 107 & 12 & 7 & 13 \\
Learned Joint & signed-loss predictor & 197 & 90 & 55 & 76 \\
\midrule
\multicolumn{6}{@{}l}{\textit{Baselines}} \\
TRACE~\cite{trace} & none & 408 & 277 & 157 & 203 \\
CADOC~\cite{cadoc} & none & 11 & 9 & 11 & 8 \\
Self-GC~\cite{selfgc} & none & 13 & 191 & 334 & 486 \\
ASM (official protocol)~\cite{androtmem} & none & 0 & n/a & n/a & n/a \\
\midrule
\multicolumn{6}{@{}l}{\textit{\oursfb mechanism controls}} \\
FIFO (oldest first) & none & 10 & 8 & 4 & 6 \\
Thumbnail, value order & none & 152 & 33 & 10 & 21 \\
Thumbnail, recency order & none & 69 & 36 & 10 & 19 \\
+ ledger commit & none & 191 & 83 & 52 & 63 \\
+ relevance image retirement & none & 193 & 80 & 49 & 65 \\
+ rehearsal gate & none & 4{,}797 & 1{,}166 & 1{,}662 & 2{,}638 \\
\bottomrule
\end{tabularx}
\end{table*}

\section{Case study: step-by-step trace of AndroTMem-Bench task 7254d697}
\label{sec:supp:case}
\providecommand{\cmark}{$\checkmark$}
\providecommand{\xmark}{$\times$}

\Cref{fig:androtmem-case} summarizes the task path and the \learnedjoint memory trace. The recorded screens appear in \cref{fig:supp:case:screens1,fig:supp:case:screens2,fig:supp:case:screens3}. At the corresponding steps, \cref{tab:supp:case:steps1,tab:supp:case:steps2} show each run's prediction, the mix of representations in the \learnedjoint prompt, and the annotated source steps.

\paragraph{Task and replay.}
The 48-step reference starts in Ctrip and ends in WeChat. The task asks for Xi'an hotels for November 7--8, 2025, priced at CNY 300--600 and close to the Bell Tower. The agent must favorite two hotels, share both with Tingting on WeChat, and send the message (translated from Chinese) \emph{``These hotels are all near downtown, with easy shopping and dining.''}
\Cref{tab:supp:case:summary} compares three Qwen3-VL-8B runs: \learnedjoint and serial-gate (v11 L, 8K history budget) and full history (v9 A).
Each run receives the same recorded screen at each step, so its prediction leaves the next screen unchanged. AndroTMem-Bench scores actions against the reference and evaluates task completion at the first \textsc{finish}.
This is the longest of the eight cases among the 200 development tasks in which \learnedjoint completes the task and full history stops incomplete.

\begin{table}[!ht]
\centering
\caption{\textbf{Case 7254d697: completion and action agreement.} Step matches count through each run's first \textsc{finish}.}
\label{tab:supp:case:summary}
\footnotesize
\setlength{\tabcolsep}{4pt}
\begin{tabular}{@{}lrrr@{}}
\toprule
& \learnedjoint & Serial-gate & Full history \\
\midrule
Task complete (first-\textsc{finish}) & yes & yes & no \\
First \textsc{finish} at step & 48 & 48 & 34 \\
Step matches to first \textsc{finish} & 25/48 & 29/48 & 20/34 \\
\bottomrule
\end{tabular}
\end{table}

\paragraph{Steps 1--24: search and filters.}
At step 9, \learnedjoint supplies nine native images totaling 9{,}122 tokens. This count includes the current screen, which is outside the 8K history budget. Before step 10, the first rewrite converts the nine earlier screens to UI-text entries and keeps the current screen native, reducing the total to 1{,}415 tokens. Rewrites before steps 16 and 21 again leave one native image alongside UI text.
All three runs match the city entry, check-out date, date confirmation, price bounds, price-filter application, and landmark query (steps 6, 10, 11, 15, 17, 19, and 21).

\paragraph{Steps 25--34: first share and early stop.}
All three runs match the reference when it favorites the first hotel (25), chooses WeChat (27), waits for it to load (28), and selects Tingting (31).
The recorded replay returns to Ctrip at steps 33--34. Full history emits \textsc{finish} at step 34, ending its scored run before the second hotel and chat message.
Both controller runs continue. Full history emits \textsc{finish} at 11 of the 14 remaining steps in the diagnostic continuation (gray in \cref{tab:supp:case:steps2}).

\paragraph{Steps 35--48: second share and chat message.}
Both controllers match the reference when it favorites the second hotel (36), opens the share panel and chooses WeChat (37--38), enters and selects Tingting (41--42), sends the second hotel card (43), stays in WeChat (44), and taps Send in the chat (47).
\learnedjoint retains the earlier Ctrip source screens (steps 7, 12, 22, 24, 26, and 27) as UI text. By step 41, placeholders stand in for the earlier recipient screens (30 and 31), and Tingting's name remains available in the instruction.
Both emit \textsc{finish} at step 48 and satisfy the benchmark's task-level success criterion.
During steps 35--48, \learnedjoint supplies 1--4 native screens and 2{,}354--5{,}375 observation tokens.

\begin{figure*}[!tp]
\centering
\scriptsize
\setlength{\tabcolsep}{1.5pt}
\begin{tabular}{@{}*{8}{>{\centering\arraybackslash}p{0.118\textwidth}}@{}}
\includegraphics[width=\linewidth]{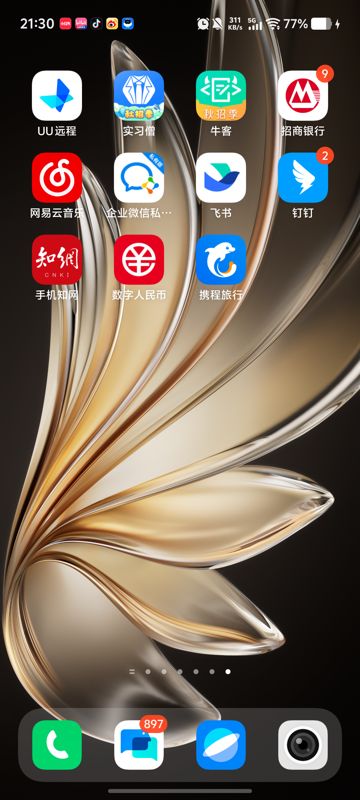} & \includegraphics[width=\linewidth]{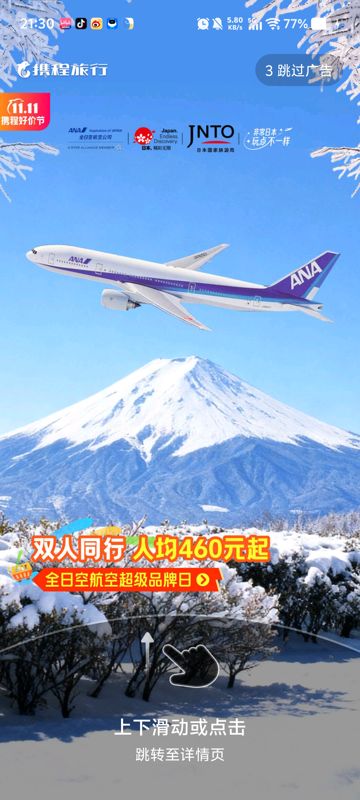} & \includegraphics[width=\linewidth]{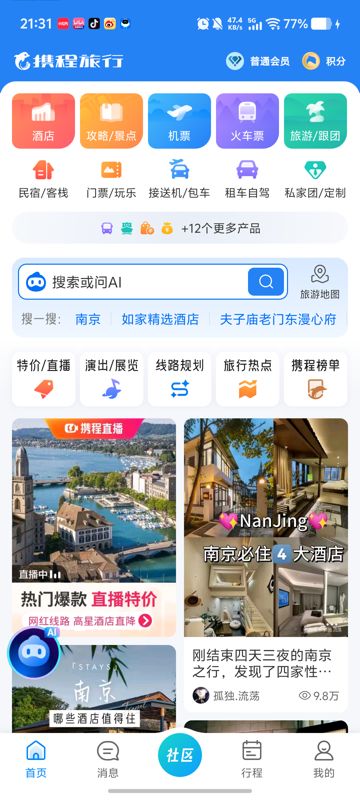} & \includegraphics[width=\linewidth]{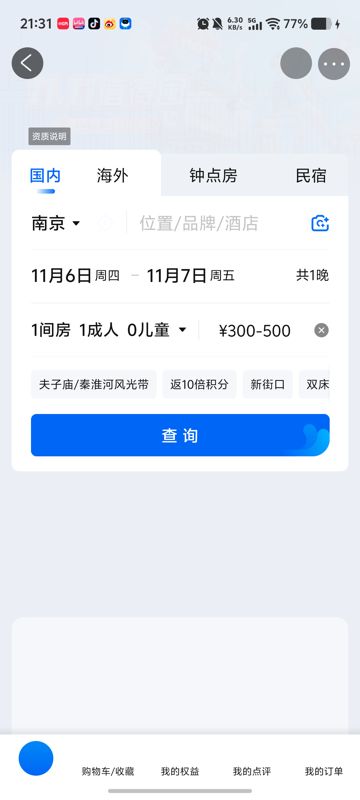} & \includegraphics[width=\linewidth]{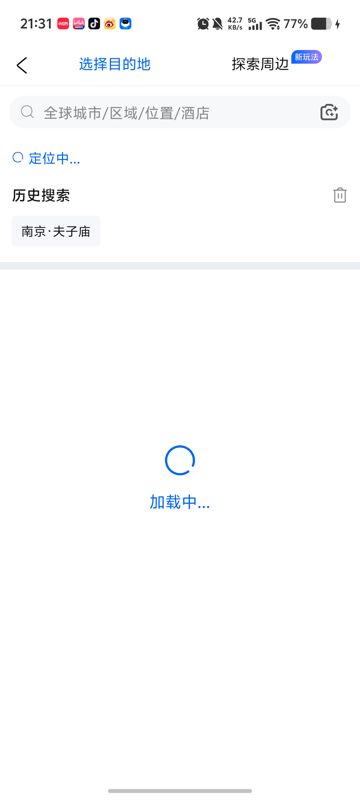} & \includegraphics[width=\linewidth]{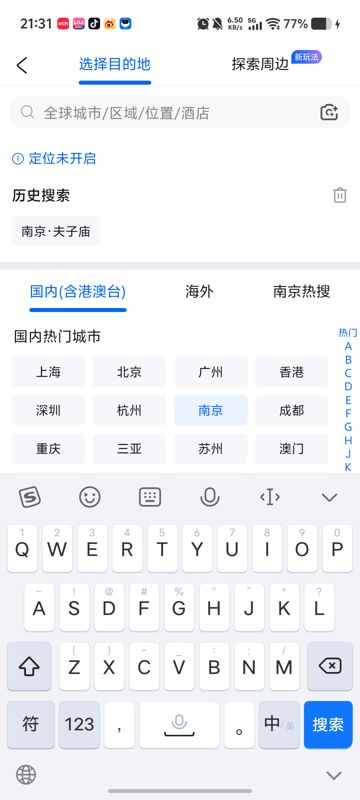} & \includegraphics[width=\linewidth]{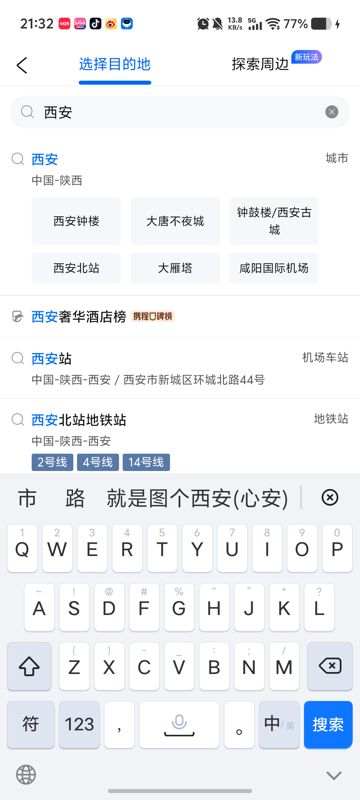} & \includegraphics[width=\linewidth]{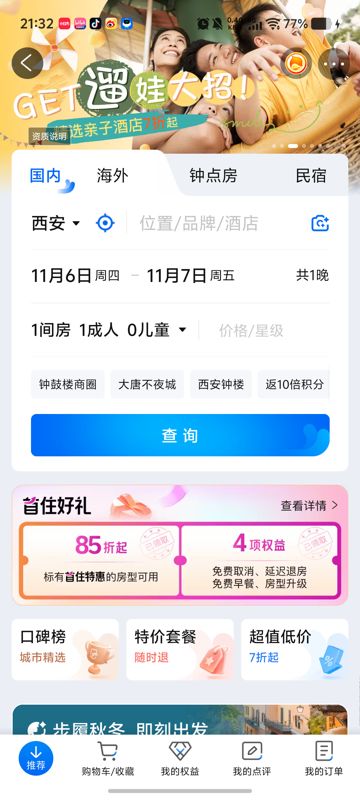} \\
\textbf{1} Open Ctrip & \textbf{2} Wait for Ctrip & \textbf{3} Open hotels & \textbf{4} Open city list & \textbf{5} Wait for cities & \textbf{6} Type Xi'an & \textbf{7} Select Xi'an & \textbf{8} Open calendar \\[3pt]
\includegraphics[width=\linewidth]{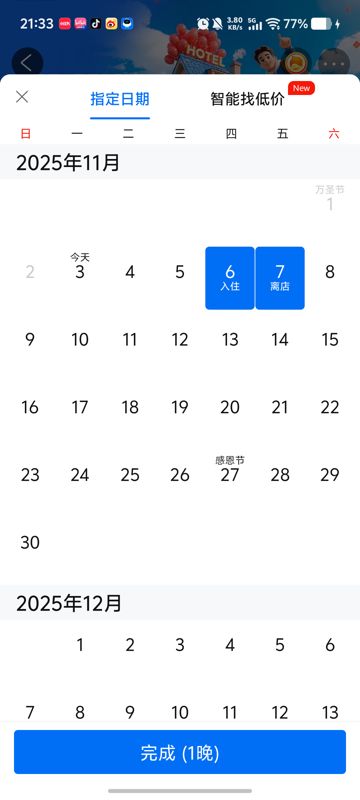} & \includegraphics[width=\linewidth]{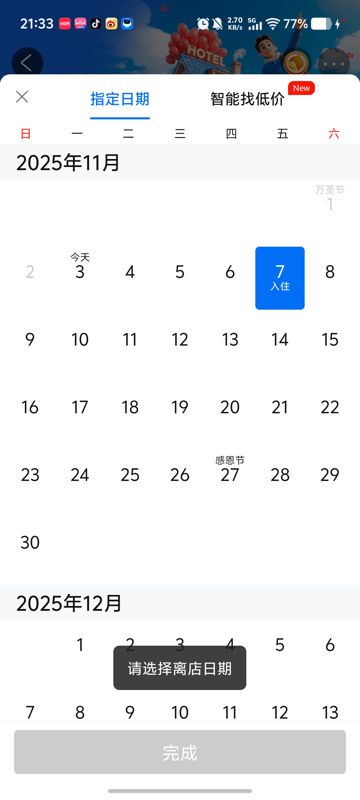} & \includegraphics[width=\linewidth]{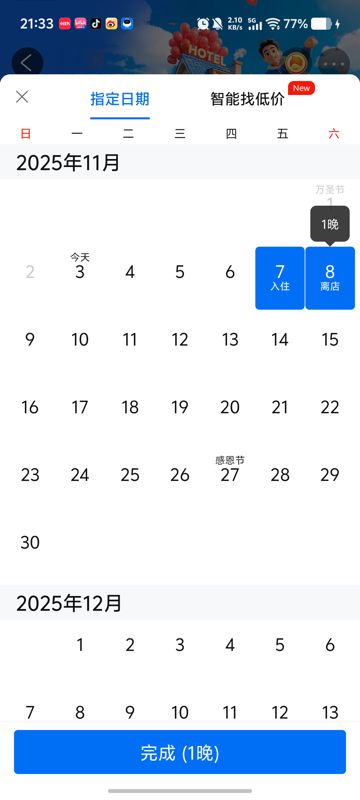} & \includegraphics[width=\linewidth]{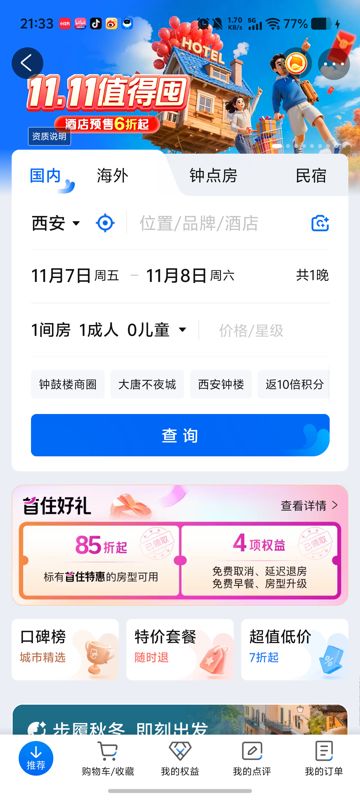} & \includegraphics[width=\linewidth]{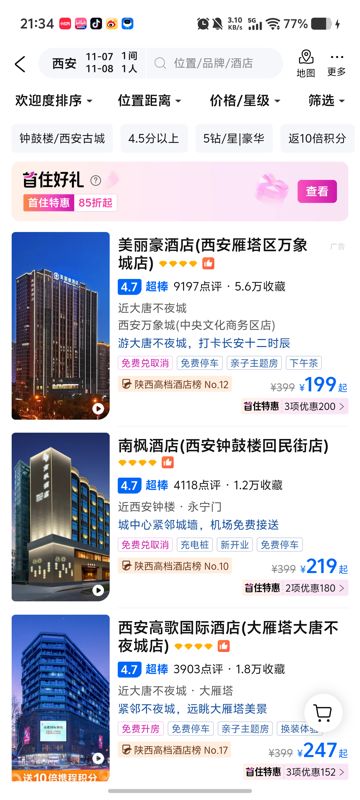} & \includegraphics[width=\linewidth]{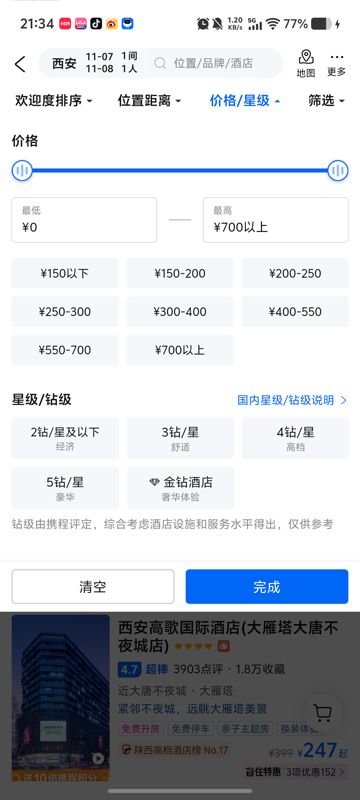} & \includegraphics[width=\linewidth]{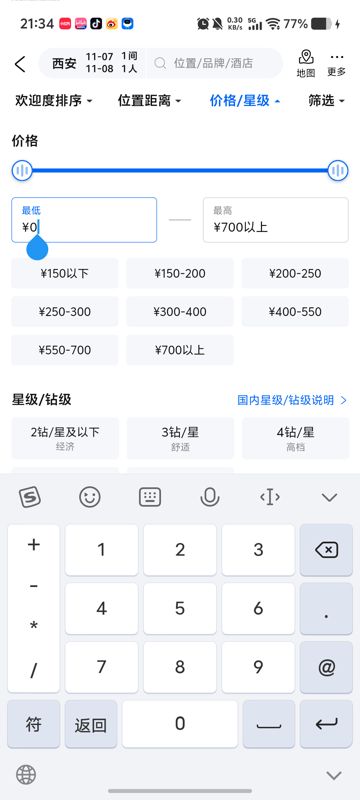} & \includegraphics[width=\linewidth]{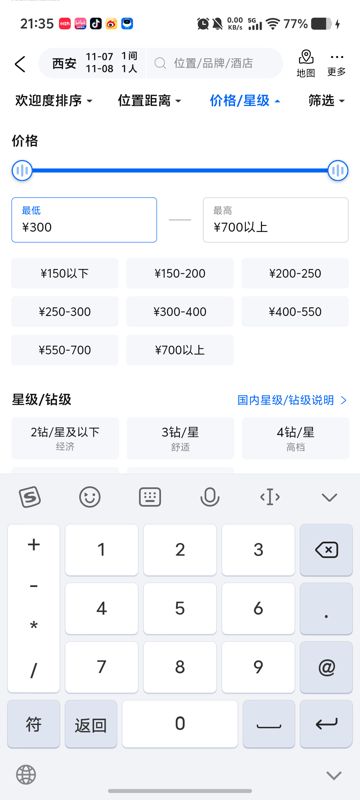} \\
\textbf{9} Check-in & \textbf{10}$^{\dagger}$ Check-out & \textbf{11} Confirm dates & \textbf{12} Search hotels & \textbf{13} Price filter & \textbf{14} Focus min. & \textbf{15} Enter 300 & \textbf{16}$^{\dagger}$ Focus max. \\[3pt]
\end{tabular}
\caption{\textbf{Set the destination, dates, and price (steps 1--16).} The reference selects Xi'an and November 7--8, searches for hotels, and starts the CNY 300--600 filter. Labels identify the reference action associated with each recorded screen. $^{\dagger}$ marks a \learnedjoint rewrite before the step.}
\label{fig:supp:case:screens1}
\end{figure*}

\begin{figure*}[!tp]
\centering
\scriptsize
\setlength{\tabcolsep}{1.5pt}
\begin{tabular}{@{}*{8}{>{\centering\arraybackslash}p{0.118\textwidth}}@{}}
\includegraphics[width=\linewidth]{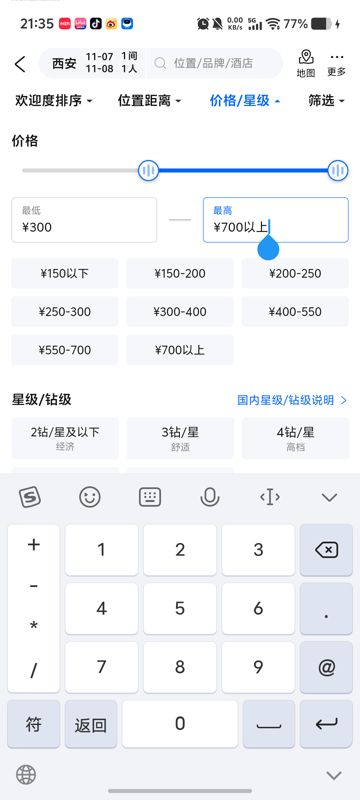} & \includegraphics[width=\linewidth]{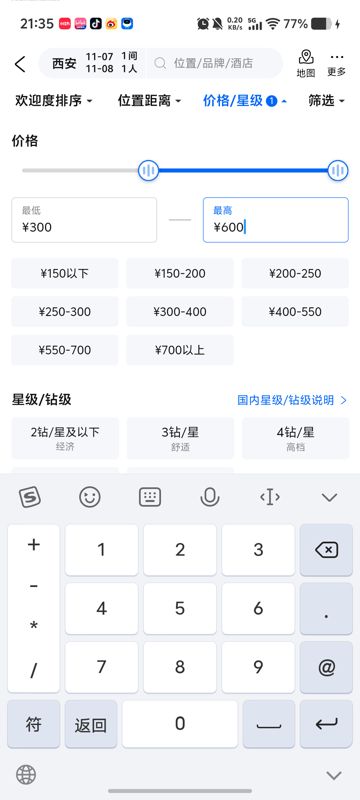} & \includegraphics[width=\linewidth]{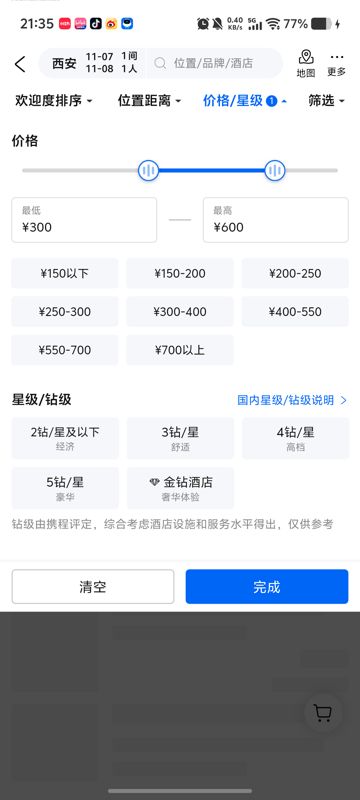} & \includegraphics[width=\linewidth]{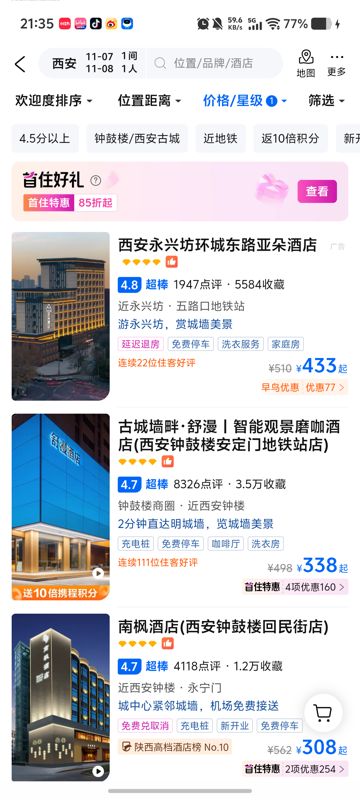} & \includegraphics[width=\linewidth]{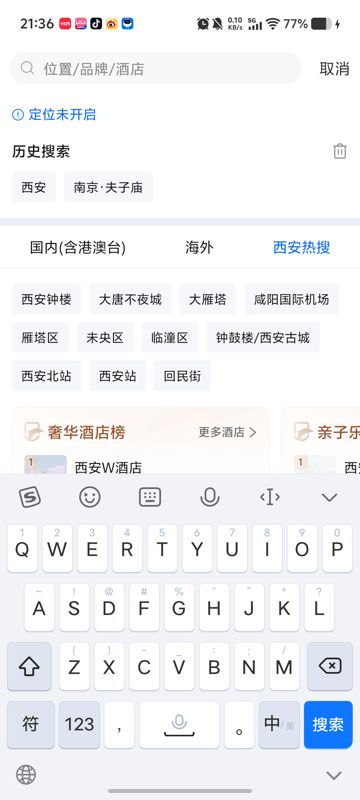} & \includegraphics[width=\linewidth]{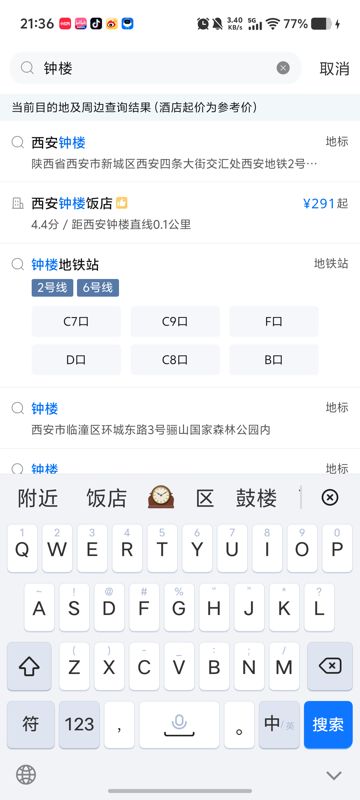} & \includegraphics[width=\linewidth]{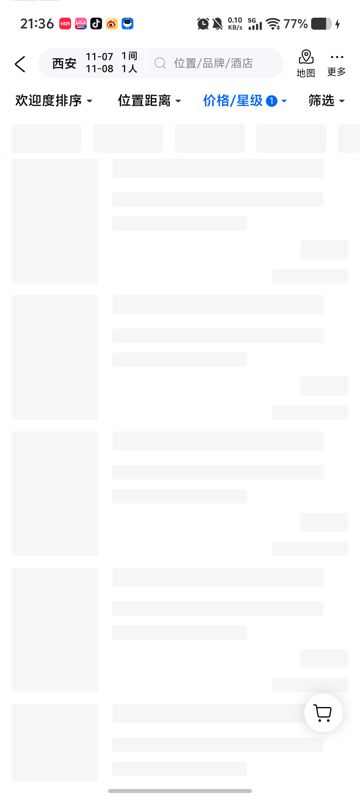} & \includegraphics[width=\linewidth]{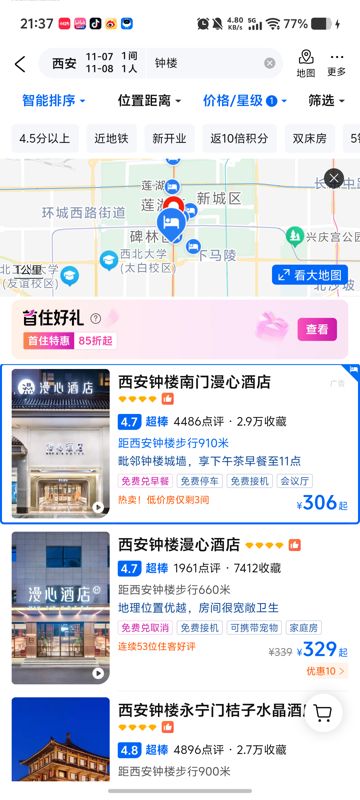} \\
\textbf{17} Enter 600 & \textbf{18} Hide keyboard & \textbf{19} Apply price & \textbf{20} Location search & \textbf{21}$^{\dagger}$ Bell Tower & \textbf{22} Select landmark & \textbf{23} Wait for results & \textbf{24} Open hotel 1 \\[3pt]
\includegraphics[width=\linewidth]{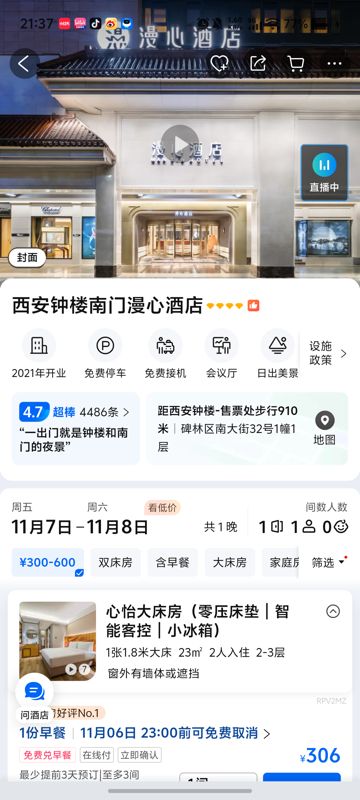} & \includegraphics[width=\linewidth]{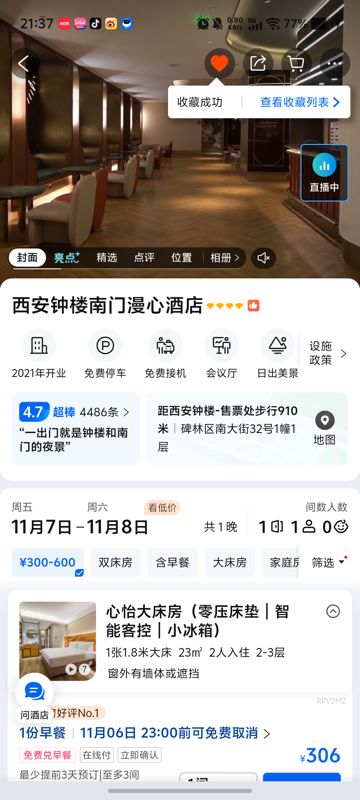} & \includegraphics[width=\linewidth]{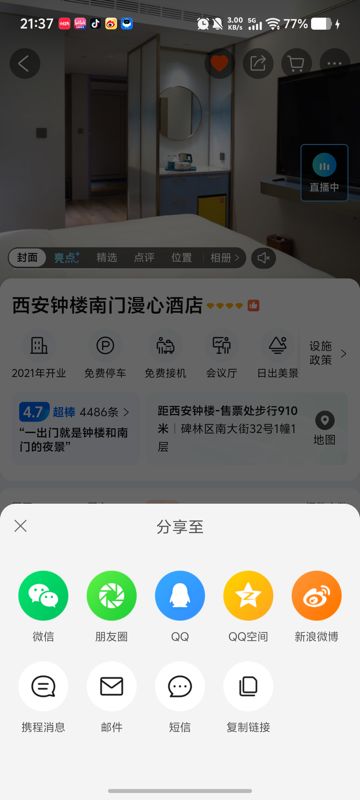} & \includegraphics[width=\linewidth]{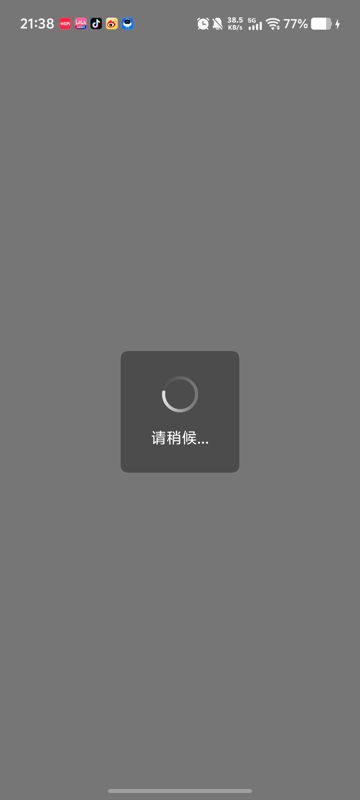} & \includegraphics[width=\linewidth]{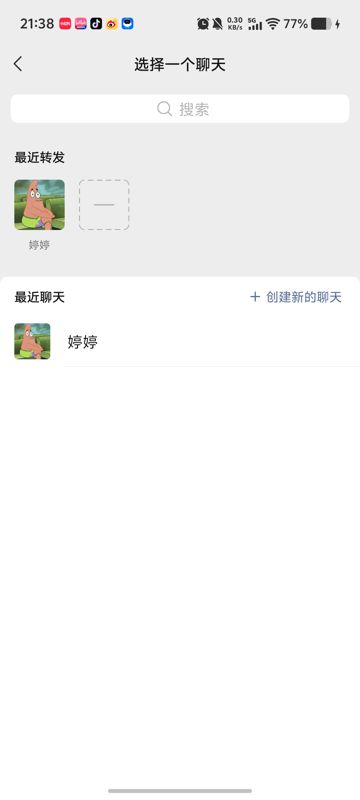} & \includegraphics[width=\linewidth]{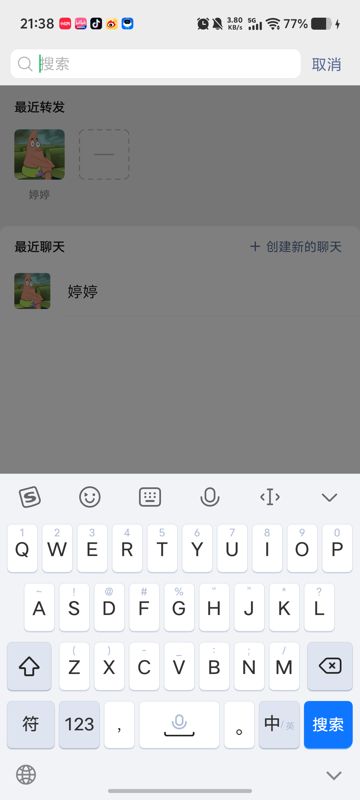} & \includegraphics[width=\linewidth]{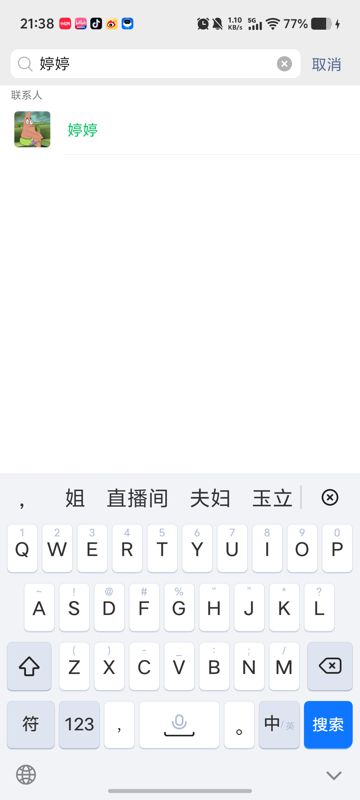} & \includegraphics[width=\linewidth]{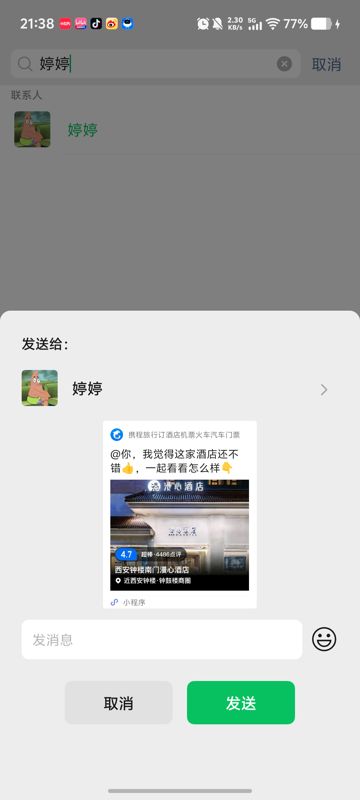} \\
\textbf{25} Favorite hotel & \textbf{26}$^{\dagger}$ Open share & \textbf{27} Choose WeChat & \textbf{28} Wait for WeChat & \textbf{29} Open search & \textbf{30} Type Tingting & \textbf{31}$^{\dagger}$ Select Tingting & \textbf{32} Send hotel 1 \\[3pt]
\end{tabular}
\caption{\textbf{Filter by landmark and share the first hotel (steps 17--32).} The reference applies the price filter, selects the Bell Tower, and opens the first result. It then favorites the hotel and sends its card to Tingting through WeChat. $^{\dagger}$ marks a \learnedjoint rewrite.}
\label{fig:supp:case:screens2}
\end{figure*}

\begin{figure*}[!tp]
\centering
\scriptsize
\setlength{\tabcolsep}{1.5pt}
\begin{tabular}{@{}*{8}{>{\centering\arraybackslash}p{0.118\textwidth}}@{}}
\includegraphics[width=\linewidth]{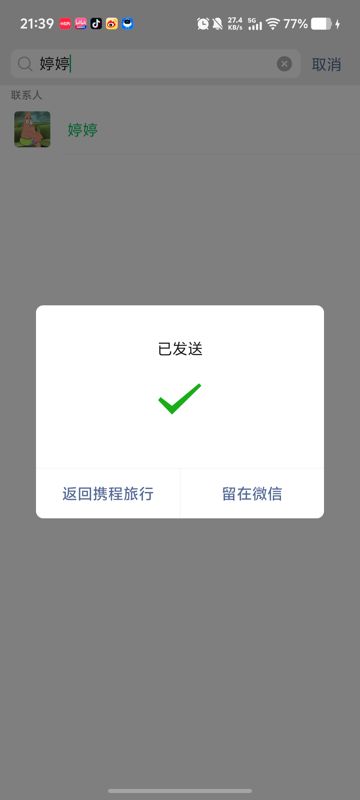} & \includegraphics[width=\linewidth]{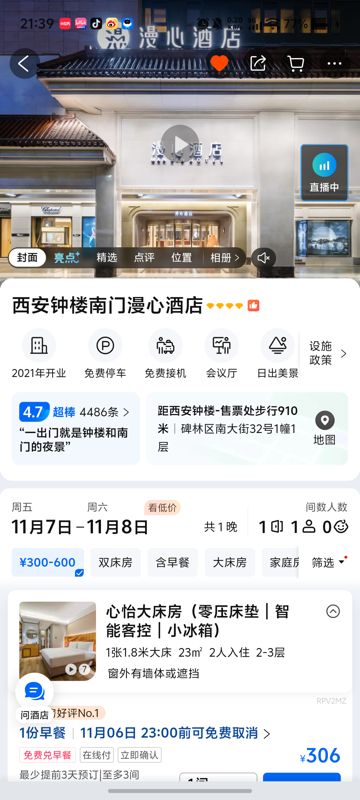} & \includegraphics[width=\linewidth]{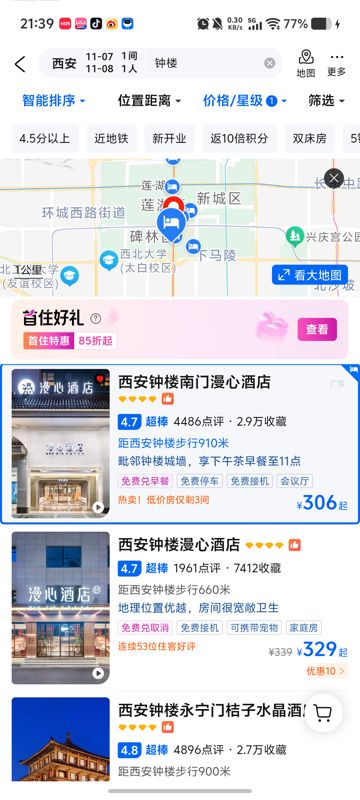} & \includegraphics[width=\linewidth]{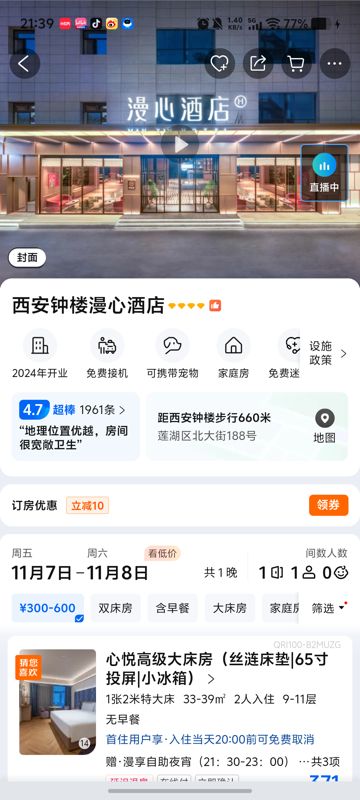} & \includegraphics[width=\linewidth]{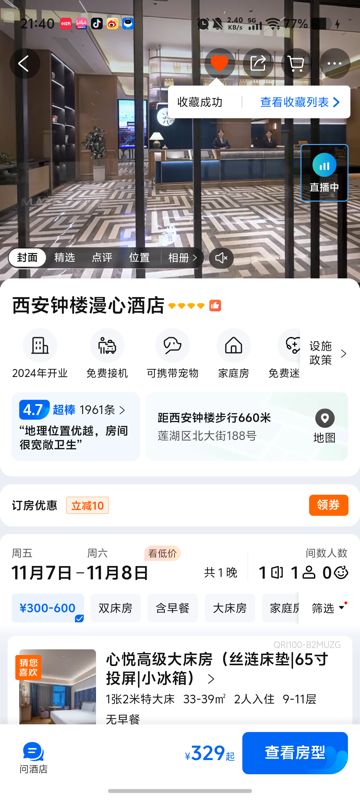} & \includegraphics[width=\linewidth]{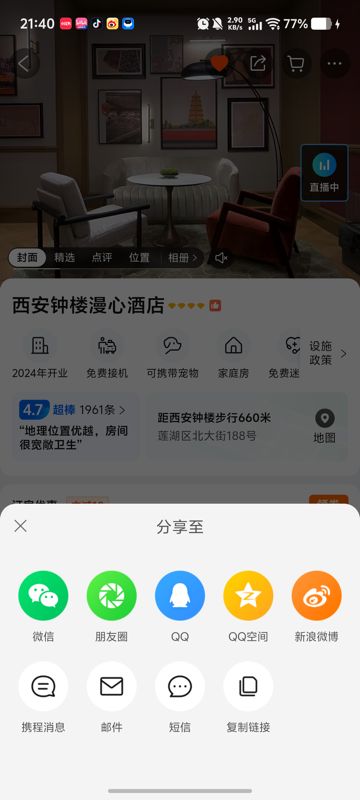} & \includegraphics[width=\linewidth]{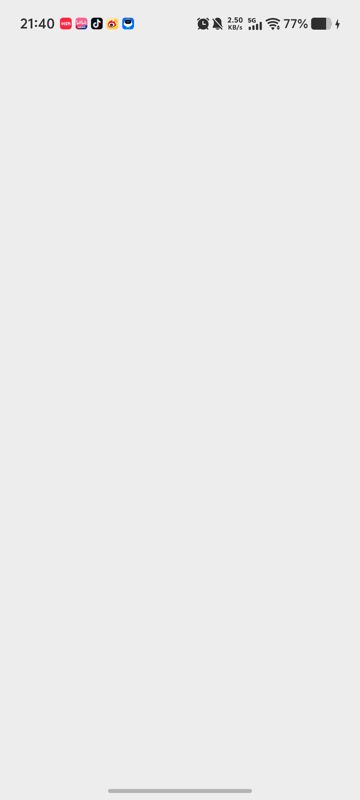} & \includegraphics[width=\linewidth]{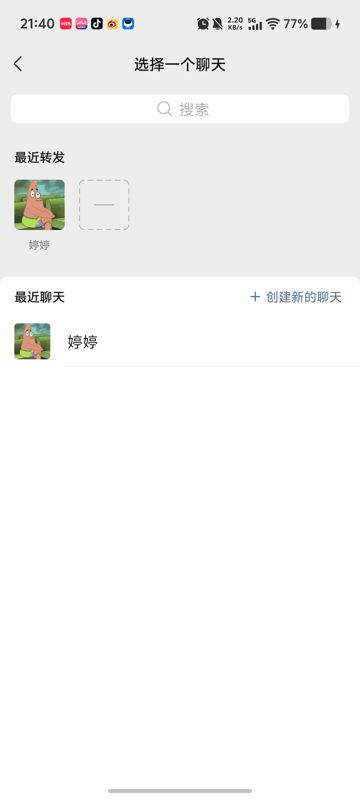} \\
\textbf{33} Return to Ctrip & \textbf{34}$^{\ddagger}$ Back to results & \textbf{35}$^{\dagger}$ Open hotel 2 & \textbf{36} Favorite hotel & \textbf{37} Open share & \textbf{38} Choose WeChat & \textbf{39}$^{\dagger}$ Wait for WeChat & \textbf{40} Open search \\[3pt]
\includegraphics[width=\linewidth]{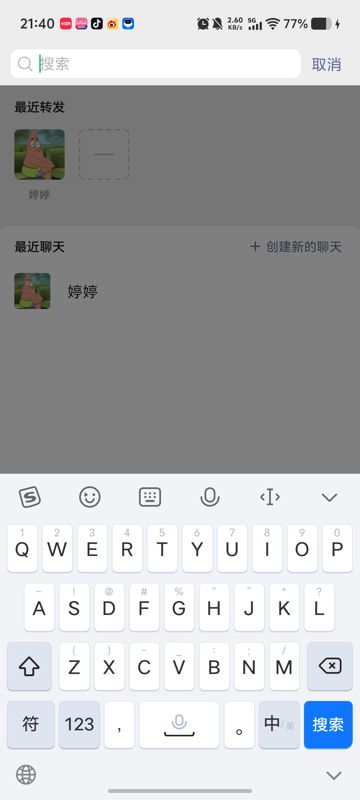} & \includegraphics[width=\linewidth]{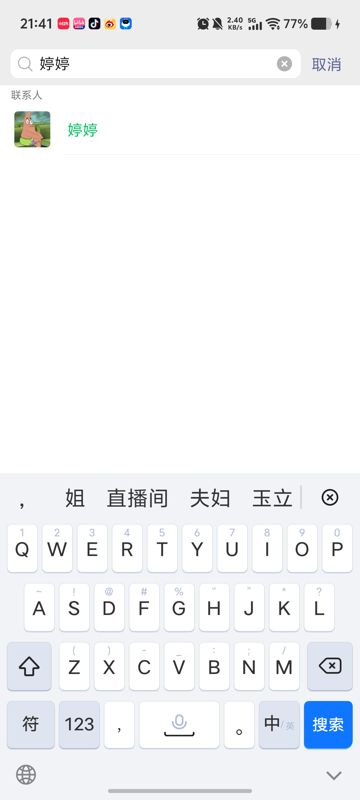} & \includegraphics[width=\linewidth]{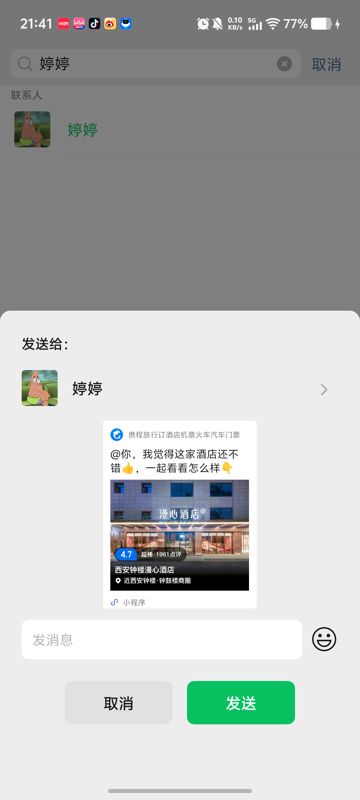} & \includegraphics[width=\linewidth]{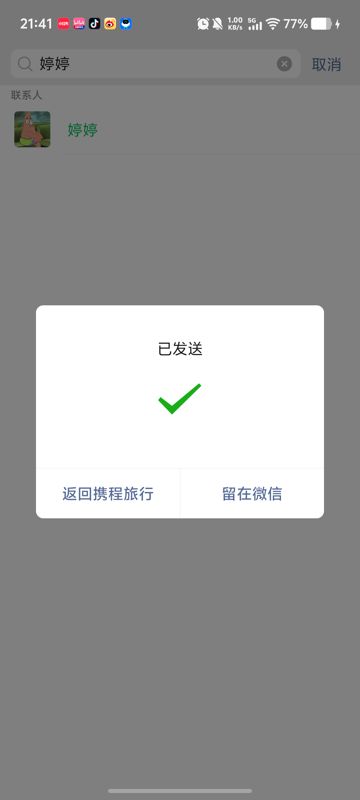} & \includegraphics[width=\linewidth]{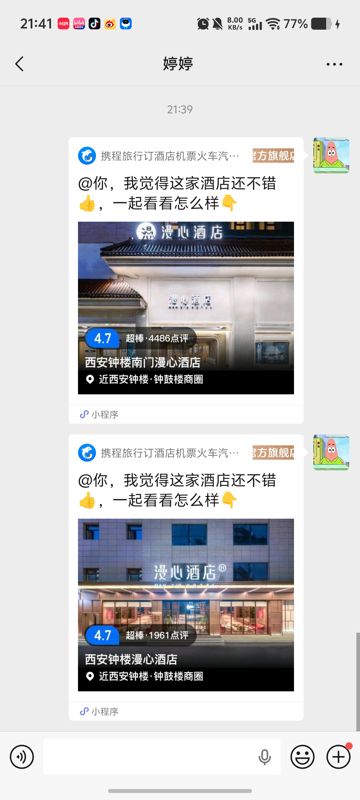} & \includegraphics[width=\linewidth]{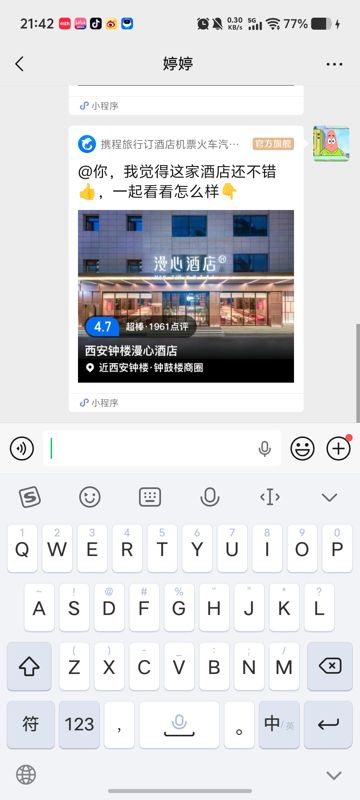} & \includegraphics[width=\linewidth]{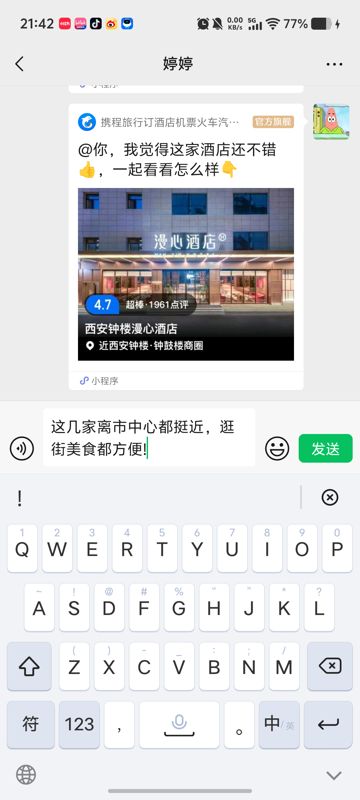} & \includegraphics[width=\linewidth]{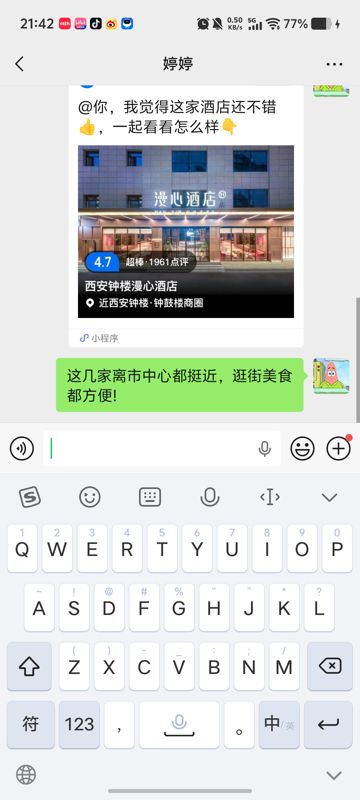} \\
\textbf{41}$^{\dagger}$ Type Tingting & \textbf{42} Select Tingting & \textbf{43}$^{\dagger}$ Send hotel 2 & \textbf{44} Stay in WeChat & \textbf{45}$^{\dagger}$ Focus chat & \textbf{46} Type message & \textbf{47}$^{\dagger}$ Send message & \textbf{48} \textsc{finish} \\[3pt]
\end{tabular}
\caption{\textbf{Share the second hotel and send the chat message (steps 33--48).} The reference returns to the Ctrip results, favorites a second hotel, and shares it with Tingting. It then sends the requested message in WeChat. $^{\dagger}$ marks a \learnedjoint rewrite. $^{\ddagger}$ marks full history's first \textsc{finish}.}
\label{fig:supp:case:screens3}
\end{figure*}

\begin{table*}[!tp]
\centering
\caption{\textbf{Step-by-step predictions and evidence during hotel search (steps 1--24).} \cmark{} marks a reference match and \xmark{} a mismatch. Joint I/T/P counts native images, UI-text entries, and placeholders, including the current screen. Joint tokens counts their tokens. Source steps are earlier observations marked as critical in the benchmark annotations. $^{\dagger}$ marks a \learnedjoint rewrite before the step.}
\label{tab:supp:case:steps1}
\scriptsize
\setlength{\tabcolsep}{3.2pt}
\renewcommand{\arraystretch}{1.05}
\begin{tabular}{@{}r l l l l l c r l@{}}
\toprule
Step & Ref. action & UI operation & \learnedjoint & Serial-gate & Full history & Joint I/T/P & Joint tokens & Source steps \\
\midrule
1 & open Ctrip & Launch Ctrip & open Ctrip \cmark & open Ctrip \cmark & open Ctrip \cmark & 1/0/0 & 1{,}036 & -- \\
2 & wait & Wait for the app to open & tap \xmark & tap \xmark & tap \xmark & 2/0/0 & 2{,}011 & -- \\
3 & tap & Open hotel booking & tap \cmark & tap \cmark & tap \cmark & 3/0/0 & 3{,}018 & -- \\
4 & tap & Open city selection & tap \cmark & tap \cmark & tap \cmark & 4/0/0 & 4{,}037 & -- \\
5 & wait & Wait: page not loaded & type Xi'an \xmark & type Xi'an \xmark & type Xi'an \xmark & 5/0/0 & 5{,}044 & -- \\
6 & type Xi'an & Enter city Xi'an & type Xi'an \cmark & type Xi'an \cmark & type Xi'an \cmark & 6/0/0 & 6{,}050 & 4 \\
7 & tap & Select Xi'an from the results & tap \cmark & tap \cmark & tap \cmark & 7/0/0 & 7{,}073 & 6 \\
8 & tap & Open date selection & tap \xmark & tap \xmark & tap \xmark & 8/0/0 & 8{,}096 & 7 \\
9 & tap & Select check-in date & tap \xmark & tap \xmark & tap \xmark & 9/0/0 & 9{,}122 & -- \\
10$^{\dagger}$ & tap & Select check-out date & tap \cmark & tap \cmark & tap \cmark & 1/9/0 & 1{,}415 & 9 \\
11 & tap & Confirm dates & tap \cmark & tap \cmark & tap \cmark & 2/9/0 & 2{,}420 & 9, 10 \\
12 & tap & Search hotels & tap \cmark & tap \xmark & tap \cmark & 3/9/0 & 3{,}426 & 6, 11 \\
13 & tap & Open price filter & tap \xmark & tap \xmark & tap \xmark & 4/9/0 & 4{,}432 & -- \\
14 & tap & Focus lower price bound & tap \xmark & tap \cmark & tap \cmark & 5/9/0 & 5{,}439 & -- \\
15 & type 300 & Lower bound 300 & type 300 \cmark & type 300 \cmark & type 300 \cmark & 6/9/0 & 6{,}446 & -- \\
16$^{\dagger}$ & tap & Focus upper price bound & type 600 \xmark & tap \cmark & tap \cmark & 1/15/0 & 1{,}643 & -- \\
17 & type 600 & Upper bound 600 & type 600 \cmark & type 600 \cmark & type 600 \cmark & 2/15/0 & 2{,}647 & -- \\
18 & tap & Close keyboard & tap \xmark & tap \xmark & tap \xmark & 3/15/0 & 3{,}656 & -- \\
19 & tap & Apply price filter & tap \cmark & tap \cmark & tap \cmark & 4/15/0 & 4{,}660 & 6, 15, 17 \\
20 & tap & Open location search & tap \xmark & tap \xmark & tap \xmark & 5/15/0 & 5{,}667 & -- \\
21$^{\dagger}$ & type Bell Tower & Landmark Bell Tower & type Bell Tower \cmark & type Bell Tower \cmark & type Bell Tower \cmark & 1/20/0 & 1{,}834 & 6 \\
22 & tap & Select the landmark & tap \xmark & tap \xmark & tap \xmark & 2/20/0 & 2{,}838 & 7 \\
23 & wait & Wait: results not loaded & tap \xmark & wait \cmark & wait \cmark & 3/20/0 & 3{,}841 & -- \\
24 & tap & Open first filtered hotel & tap \xmark & tap \xmark & tap \xmark & 4/20/0 & 4{,}849 & 6, 11, 19, 21 \\
\bottomrule
\end{tabular}
\end{table*}

\begin{table*}[!tp]
\centering
\caption{\textbf{Step-by-step predictions and evidence during sharing and messaging (steps 25--48).} Columns follow \cref{tab:supp:case:steps1}. $^{\ddagger}$ marks the end of scoring for full history at its first \textsc{finish} (step 34). Gray entries record its diagnostic continuation.}
\label{tab:supp:case:steps2}
\scriptsize
\setlength{\tabcolsep}{3.2pt}
\renewcommand{\arraystretch}{1.05}
\begin{tabular}{@{}r l l l l l c r l@{}}
\toprule
Step & Ref. action & UI operation & \learnedjoint & Serial-gate & Full history & Joint I/T/P & Joint tokens & Source steps \\
\midrule
25 & tap & Favorite the hotel & tap \cmark & tap \cmark & tap \cmark & 5/20/0 & 5{,}854 & 22 \\
26$^{\dagger}$ & tap & Open share panel & tap \xmark & tap \cmark & tap \cmark & 1/25/0 & 2{,}017 & 25, 24 \\
27 & tap & Choose WeChat & tap \cmark & tap \cmark & tap \cmark & 2/25/0 & 3{,}021 & 26 \\
28 & wait & Wait for WeChat & wait \cmark & wait \cmark & wait \cmark & 3/25/0 & 4{,}027 & -- \\
29 & tap & Open WeChat search & tap \xmark & tap \xmark & tap \xmark & 4/25/0 & 5{,}032 & -- \\
30 & type Tingting & Enter contact Tingting & tap \xmark & tap \xmark & tap \xmark & 5/25/0 & 6{,}040 & -- \\
31$^{\dagger}$ & tap & Select Tingting & tap \cmark & tap \cmark & tap \cmark & 1/27/3 & 2{,}210 & 30 \\
32 & tap & Send (first share) & type message \xmark & type message \xmark & type message \xmark & 2/27/3 & 3{,}213 & 31, 26, 24 \\
33 & tap & Return to Ctrip & tap \xmark & tap \xmark & tap \xmark & 3/27/3 & 4{,}217 & -- \\
34 & tap & Back to the results list & tap \xmark & tap \xmark & \textsc{finish} \xmark\,$^{\ddagger}$ & 4/27/3 & 5{,}224 & -- \\
35$^{\dagger}$ & tap & Open second hotel & tap \xmark & tap \xmark & \textcolor{ink!45}{\textsc{finish}} & 1/28/6 & 2{,}354 & 7, 24 \\
36 & tap & Favorite the hotel & tap \cmark & tap \cmark & \textcolor{ink!45}{\textsc{finish}} & 2/28/6 & 3{,}360 & 24, 22 \\
37 & tap & Open share panel & tap \cmark & tap \cmark & \textcolor{ink!45}{\textsc{finish}} & 3/28/6 & 4{,}366 & -- \\
38 & tap & Choose WeChat & tap \cmark & tap \cmark & \textcolor{ink!45}{\textsc{finish}} & 4/28/6 & 5{,}375 & 26, 27 \\
39$^{\dagger}$ & wait & Wait: WeChat not loaded & open WeChat \xmark & open WeChat \xmark & \textcolor{ink!45}{\textsc{finish}} & 1/32/6 & 2{,}509 & -- \\
40 & tap & Open WeChat search & tap \xmark & tap \xmark & \textcolor{ink!45}{\textsc{finish}} & 2/32/6 & 3{,}515 & 6, 11, 19, 21 \\
41$^{\dagger}$ & type Tingting & Enter contact Tingting & type Tingting \cmark & type Tingting \cmark & \textcolor{ink!45}{\textsc{finish}} & 1/32/8 & 2{,}586 & 30, 31 \\
42 & tap & Select Tingting & tap \cmark & tap \cmark & \textcolor{ink!45}{\textsc{finish}} & 2/32/8 & 3{,}592 & 12 \\
43$^{\dagger}$ & tap & Send (second share) & tap \cmark & tap \cmark & \textcolor{ink!45}{type message} & 1/32/10 & 2{,}662 & 26, 31 \\
44 & tap & Stay in WeChat & tap \cmark & tap \cmark & \textcolor{ink!45}{tap} & 2/32/10 & 3{,}665 & 26 \\
45$^{\dagger}$ & tap & Focus the chat input & type message \xmark & type message \xmark & \textcolor{ink!45}{\textsc{finish}} & 1/32/12 & 2{,}734 & -- \\
46 & type message & Type the message & tap \xmark & type message \cmark & \textcolor{ink!45}{\textsc{finish}} & 2/32/12 & 3{,}741 & 31 \\
47$^{\dagger}$ & tap & Send the message & tap \cmark & tap \cmark & \textcolor{ink!45}{tap} & 1/32/14 & 2{,}807 & 31, 32 \\
48 & \textsc{finish} & End of task & \textsc{finish} \cmark & \textsc{finish} \cmark & \textcolor{ink!45}{\textsc{finish}} & 2/32/14 & 3{,}812 & -- \\
\bottomrule
\end{tabular}
\end{table*}

\section{Joint-controller search details}
\label{sec:supp:controller}
\label{sec:supp:learned-design}

This section details the search used by the loss-guided joint controller in \cref{sec:method:planner}. The reported Learned Joint measurements use their declared unadapted reader.
The reference search configuration uses at most $M=8$ chronological quantile boundaries, a total beam width $W=16$, 64-native-position cost bins, and $K=4$ reference reads including the current call.
The native processor, source-text extraction, input permissions, archive access, and exact budget accounting are fixed within every controller comparison.
Native-thumbnail and feature-pooling results carry separate interface labels.
The complete-prompt input cap reserves the same declared maximum generation length within the reader's context limit in every arm.

\paragraph{Candidate and boundary construction.}
Each historical entry has canonical native image-plus-text, supported thumbnail-plus-identical-text, text-only, and provenance-placeholder renderings.
The candidate bank stores source IDs, extraction offsets, image identities, preprocessing settings, and measured native costs.
The pooled-feature bank stores final and DeepStack feature grids, their common pooling map, aligned language-side positions, and the adapter/checkpoint hash.
Feature caching applies only within a fixed checkpoint; visual training recomputes adapted features rather than treating old detached caches as differentiable inputs.
A legal change is source-available and non-expanding in native cost; no ordering of semantic quality is imposed.
Crops are added only after the same reproducible extractor is available to all methods.
Thumbnail candidates use supported visual-token counts.
Exactly identical renderings are deduplicated.

A current prefix and the minimum native completion give a feasibility lower bound for each candidate boundary.
The search considers at most $M$ evenly spaced indices from the eligible ordered boundaries, always retaining a full minimum-cost completion as a protected finalist even when its first edit is outside that set.
The unchanged plan is protected separately if both hard caps permit it, as is the serial allocator's exactly verified prepared assignment.
The lowest-cost completion is a search safeguard, not a proof that all tokenization/template effects are additive.
Its complete rendering is checked just like every other finalist.

\paragraph{Beam expansion and exact validation.}
For boundary $b$, entries before $b$ remain unchanged and $b$ is required to change.
Later legal assignments are expanded, retaining at most $W$ partial states in total, with cost-bin diversity.
Partial rankings may use predicted risk and resource bounds; they are approximate.
Budget rejection uses actual accumulated native cost and the minimum attainable remainder, never the rounded bin label alone.
Each completed plan is rendered through the actual chat template and processor, then rechecked against managed-history and complete-prompt caps.
The earliest changed cache identity is recomputed after rendering rather than charging from the nominal boundary alone.
The protected no-op, minimum completion, and prepared serial assignment remain outside ordinary beam pruning.
Prepared-proposal construction is performed and charged once in each arm; additional joint expansion must fit the common total search allowance rather than receiving a full extra allocation.
Keeping the serial proposal protects candidate coverage under a common plan score, not end-to-end dominance when joint overhead is higher.

If immutable instructions, current input, actions, and required markers alone exceed the total cap, report structural infeasibility.
If the bounded search finds no exactly feasible plan without this certificate, report search failure.
Both invoke the declared common context-limit handling; neither silently deletes protected interactions or raises the limit.
The minimum-completion safeguard does not imply a global optimum or a feasibility proof for every native template.

\paragraph{Executable serial controls.}
The primary serial allocator searches only nontrivial exactly feasible assignments, $\mathcal F_t^{\rm edit}$.
Its assignment objective is predicted decision loss plus $\lambda$ times unpaid materialization/access and $K$ reference-read cost.
Writing the prepared assignment explicitly,
\begin{equation}
\begin{split}
 A_t\approx\arg\min_{P\in\mathcal F_t^{\rm edit}}
 \big[\widehat D_t(P)+\lambda\big(\widehat C_t^{\rm mat}(P)\\
 +K g_\xi^{\rm read}(L_t(P),\widehat o_t)\big)\big].
\end{split}
\end{equation}
It omits the current shared prefill reconstruction term when choosing the assignment, then fixes that prepared assignment $A_t$.
The allocator expands slots chronologically with the same total-width, cost-diversified beam machinery, but without boundary conditioning or a cache-position term in its rankings.
Its minimum-cost changed completion is protected and every finalist is rendered exactly; this remains an approximate allocator.
The second stage evaluates $A_t$ and feasible no-op with the same full loss--cost objective and cache model as joint search.
If no-op violates a hard cap, the prepared feasible update must be applied; if $\mathcal F_t^{\rm edit}$ is empty, only feasible no-op can be selected.
An infeasible bounded-search outcome uses the common logged handling described above.
This matched-gate comparison isolates the assignment--boundary coupling while sharing the predictor.
Complete-score ties prefer feasible no-op, then use a fixed canonical candidate-ID order in all controls.

\section{Vision-adaptation training details}
\label{sec:supp:visiontraining}

This section describes the offline visual-adaptation stage of \cref{sec:method:training} as run on Qwen3-VL-8B.
A is the original reader, B is full-history vision-LoRA SFT, and C is mixed-history training.
The study covers one reader: other families would each need their own validation of the pooling and LoRA interfaces, and we did not run them.
The loss predictor of the controller and the vision adapter are different trained components: the former estimates replacement risk, the latter changes the visual features supplied to the decoder.

\paragraph{Trainable parameters.}
The language decoder, the original vision weights, and the native mergers stay frozen.
LoRA (rank 16, $\alpha=32$, dropout 0.05) is attached to the attention (\texttt{qkv}, \texttt{proj}) and MLP (\texttt{linear\_fc1}, \texttt{linear\_fc2}) projections of zero-based vision blocks 23--26 of the 27-block encoder, 1.14M trainable parameters.
Qwen3-VL passes the decoder a final merger stream and three DeepStack streams tapped at blocks 8, 16, and 24; this scope changes the final stream and the tap at block 24, while the taps at blocks 8 and 16 are unadapted.
The mergers and the decoder stay in the differentiable path during training, so activation and input-gradient costs through the decoder are part of the measured training cost (\cref{tab:supp:vision:resources}).

\paragraph{Pooled visual levels.}
A pooled level applies adaptive average pooling to the merged-token grid of an image, from $H_2\times W_2$ to $\lceil H_2/s\rceil\times\lceil W_2/s\rceil$ with $s=2$ or $4$, using the same map on all four streams.
The pooled image therefore keeps the four-stream interface, and its visual placeholders and M-RoPE positions come from the pooled grid.
The operator has no trainable parameters, and its full-grid setting reproduces the unpooled interface exactly (checked by a unit test).
Pooling is not prefix truncation: the $s=4$ grid is not a prefix of the $s=2$ grid.
The history bank for training and for the fixed-state evaluation is, from richest to poorest, full image, $s=2$, $s=4$, UI text, and placeholder; the current observation is always full.
The native-resolution thumbnails of the controller-only experiments are a different operation and are not part of this bank.
At deployment the serving checkpoint computes the pooled features, which reach the reader through the embedding interface; each checkpoint has its own feature identity, so features of one checkpoint are never reused by another.

\paragraph{Examples and supervision.}
Training examples come from the AndroTMem-Bench training split, which is disjoint from the 200 development episodes at the base-task level.
An example is a task and a decision step $t\le 24$ with at least three earlier screens: the history holds the reference screens before $t$ with their UI text and the reference actions taken on them (teacher forcing), the current screen is full, and the target is the reference action at $t$.
The loss is the token-normalized NLL of the reference action through the frozen decoder.
Only information available when a screen was observed enters its encoding; later actions and dependency annotations are used only as targets or for analysis.
B and C train on the same 2{,}000 (task, step) samples in the same order with the same labels (63{,}048 supervised tokens), the same LoRA scope, rank, and initialization, and the same 2{,}000 AdamW updates at learning rate $10^{-4}$ (batch 1, bf16, gradient checkpointing, one L40S).
The SlideVQA pair uses 1{,}000 training decks and the answer NLL.

\paragraph{Compression states.}
B always sees full history.
C sees states drawn by a fixed offline allocator that mirrors the deployment rule (one in-place batched rewrite, UI text counted inside the budget).
When the held history exceeds the budget $B$, one batch walks the items oldest first and moves each one level down the bank until the total falls to $B/2$; items without UI text skip the text level, and screens observed after the batch remain full.
A training state draws $B$ from 4K, 8K, and 16K, lets the batch cover a uniformly drawn number of history items between half and all of them, and with probability $p_{\rm full}=0.25$ applies no compression.
The allocator has no learned component; with a fixed seed the same function produces the states used for matched evaluation.
C's inputs are shorter on average (10.9K against 14.2K prompt tokens), so B and C differ in input length and training compute, which \cref{tab:supp:vision:resources} reports.

\paragraph{Matched evaluation.}
Each checkpoint is evaluated under full history and under exactly the same frozen compressed states: one allocator batch at 8K over the whole history, with the same per-entry levels, grids, UI text, history actions, and update times for all three checkpoints, so the evidence does not change with the checkpoint.

\paragraph{Training resources.}
\Cref{tab:supp:vision:resources} records the training cost and effective supervision of B and C.

\begin{table}[t]
  \centering
  \caption{\textbf{Training resources, Qwen3-VL-8B on AndroTMem-Bench.} One L40S (48\,GB), bf16, gradient checkpointing, batch 1, LoRA rank 16 / $\alpha$ 32 on vision blocks 23--26 (1.14M parameters), AdamW $10^{-4}$, 2{,}000 updates; identical sample order for B and C. GPU-hours count the training steps; elapsed hours add model loading and the four evaluations. The SlideVQA pair (1{,}000 decks, 9{,}195 supervised tokens) took 4.91\,h (B) and 3.34\,h (C) at 27.4 / 27.1\,GB peak. C's mixed states are shorter on average (10.9K vs.\ 14.2K prompt tokens), which is where its lower compute comes from.}
  \label{tab:supp:vision:resources}
  \small
  \begin{tabularx}{\columnwidth}{@{}Xcc@{}}
    \toprule
    Readout & B: full-history & C: mixed-history \\
    \midrule
    Examples / supervised tokens & 2{,}000 / 63{,}048 & 2{,}000 / 63{,}048 \\
    Trainable parameters / updates & 1.14M / 2{,}000 & 1.14M / 2{,}000 \\
    GPU-hours / elapsed hours & 4.79 / 6.48 & 3.68 / 5.42 \\
Peak allocated memory & 31.2\,GB & 31.2\,GB \\
    Examples / supervised tokens per second & 0.116 / 3.66 & 0.151 / 4.76 \\
    \bottomrule
  \end{tabularx}
\end{table}

\section{Evaluation protocol and statistics}
\label{sec:supp:protocol}

\paragraph{Items.}
The cross-task agent evaluations in \cref{tab:main,tab:comparators:main} use 200 development items per benchmark, drawn once by a seeded shuffle (seed 0) and reused in every run, so all arms of a comparison score the same items.
For AndroTMem-Bench these are 200 episodes of the development split, whose base tasks are disjoint from the training split used for controller labels, the loss predictor, and vision adaptation; variants of one base task stay in one split.
The document items are single-document questions of MMLongBench-Doc, LongDocURL, and XL-DocBench whose source PDF is available.
Configurations were selected on these development items, so the reported numbers are development-set estimates.

\paragraph{Serving.}
These cross-task agent evaluations use vLLM 0.30.0 on one NVIDIA L40S (48\,GB); Qwen3-VL-32B uses two L40S with tensor parallelism.
All servers use batch-invariant kernels, prefix caching, greedy decoding (temperature 0, top-$p$ 1, seed 0), at most 1{,}024 output tokens per call, and 16 concurrent tasks.
Qwen3-VL-8B runs with a 131{,}072-token context and a GPU-memory fraction of 0.84; other readers use their own context limits.
The reference and candidate arms of a paired comparison use the same server configuration.
Runs inside one job share a node; runs in different jobs may not, which matters for time and resident KV (\cref{tab:main}).
Readers trained for tool calling use the server's tool-call parser (Hermes format for Qwen3-VL); readers whose chat template does not accept tools (InternVL3.5, Gemma-3) use in-context text function calling (\cref{sec:supp:prompts}).

\paragraph{Additional readers.}
The GLM-4.6V-Flash rows of \cref{tab:main} use the same document-pair protocol (200 development items per benchmark, one L40S, identical serving configuration within a pair, 8K \oursfb\ text ladder against image-only full history).
GLM-4.6V-Flash runs with thinking disabled and has document rows only; Kimi-VL-A3B-Instruct is not included in \cref{tab:main}.

\paragraph{AndroTMem-Bench replay.}
The agent replays the recorded trajectory: at each reference step it receives the recorded screen, and the official action matcher scores its action against the reference action.
The replay advances whatever the agent predicted, and the history holds the agent's own earlier actions.
An episode with $n$ reference steps is capped at $\max(30, 2n+5)$ reader calls, and three consecutive unparsable replies end it.
Under the primary \emph{first-\textsc{finish}} rule, the episode ends at the agent's first \textsc{finish}, and the task is complete only if the official completion criterion (the final \textsc{finish} anchor and the critical dependency steps) holds at that point.
Under \emph{replay-to-end}, the official criterion is applied to the whole replay.
Costs follow the same rule: under first-\textsc{finish} only the calls up to the first \textsc{finish} count.
AMS is the mean per-step action-match score.

\paragraph{Documents.}
The agent reads a document only through tools (\cref{sec:supp:prompts}): pages are rendered at 144\,dpi, up to four per view, crops at 288\,dpi, and keyword search over the text layer returns the top five pages.
An episode is capped at 30 calls, followed by one forced final-answer call.
MMLongBench-Doc and LongDocURL apply their official rule-based scorers after answer extraction; the official protocol extracts answers with GPT-4o, and we use Qwen3-VL-8B with the official extraction prompt as a proxy, identical for all readers.
XL-DocBench uses its official evaluation script (relaxed accuracy).

\paragraph{Resource measures.}
For each task, $U$ is the sum over its reader calls of prompt tokens minus prefix-cache hits, as reported by the server.
Resident KV is the maximum over the task's time window of the server's KV-cache usage times its KV capacity; it is the occupancy of the shared pool by all concurrent requests, not the blocks of this task alone.
Time is the task's wall clock, including representation preparation, controller work, transfers, tools, and reader calls.
Ratios are taken against the full-history arm on the same items: $U$ and Time as ratios of totals, and KV as a ratio of mean per-task peaks.
A run that does not log KV-cache usage in a task window has no KV value (n/a).

\paragraph{Statistics.}
For these 200-item comparisons, standard deviations ($\pm$) come from a bootstrap with 10{,}000 resamples.
A paired difference is candidate minus reference on the common items, with a 95\% percentile bootstrap interval over clusters (2{,}000 resamples): the base task for AndroTMem-Bench (its variants share a cluster), the document for MMLongBench-Doc and LongDocURL, and the document set for XL-DocBench.
Discordant counts are items the candidate gets right and the reference wrong, and the reverse (wins/losses).
Intervals are per comparison, without multiple-comparison correction.

\section{Baseline implementation details}
\label{sec:supp:comparators}

\paragraph{Baseline reproductions.}
None of the three baselines has released code; each is re-implemented from its paper on the same reader, agent shell and serving stack, and wherever a paper defines no handling of images, history images are kept exactly as in full history.
\textbf{TRACE}~\cite{trace} keeps a subset of each frame's native visual tokens, ordered by greedy matching pursuit over instruction relevance, an OmniParser-v2 layout prior and novelty; the current frame keeps $c=50\%$ of its tokens with stride repair and every history frame $h=10\%$ with medoid repair (the paper's mild multi-step setting and its lightest repair doses, prior cap 2).
Kept rows are sent on a compact grid in raster order of their original positions, because the serving engine derives multimodal positions from the image grid; the paper keeps original positions.
\textbf{CADOC}~\cite{cadoc} replaces tool results outside a hot tail (8 responses, 12{,}800 tokens) by rule-written object Cards with a retrieval tool, and commits all pending replacements when its waiting ledger reaches the shared-suffix charge ($w_r=0.1$, $F_0=0$, guards at 16 responses or 25{,}600 tokens); token counts use the reader's tokenizer.
\textbf{Self-GC}~\cite{selfgc} asks a planner on a forked prefix for fold/mask/prune edits of tool results, rehearses them in the harness and commits when the projected pruning exceeds 30\% of the active view; the planner prompt is not published, so ours states the paper's four planning rules, the planner is the reader itself, planning is triggered when editable text reaches 30\% of the active view, and masking keeps two lines or 200 characters at each end.

\section{Prompts and action space}
\label{sec:supp:prompts}

\Cref{fig:supp:prompt:atm,fig:supp:prompt:doc} give the system prompts verbatim.
The user turn carries the task instruction (AndroTMem-Bench) or the question and the document list (documents), followed by the first observation.
Every memory policy uses the same prompts and tools; a policy changes only how earlier observations are represented in the history.

\par\medskip\noindent
\begin{minipage}{\columnwidth}
\centering
\fbox{\parbox{0.94\columnwidth}{\footnotesize\ttfamily
You are a mobile GUI agent operating an Android phone to complete the user's task.\\
Each turn you see the current screenshot. Call the `act` tool with exactly one action.\\
Coordinates are integers in 0-1000 relative to the screenshot: (0,0) top-left, (1000,1000) bottom-right; aim at the center of the target element.\\
Actions: tap/long\_press (x,y); text (value = text to type); swipe (direction up\textbar{}down\textbar{}left\textbar{}right, distance long\textbar{}medium\textbar{}short); swipe\_two\_points (x,y -\textgreater{} x\_end,y\_end); open\_app (value = app name); wait; back; home; capture\_screen; need\_feedback (value = what you need); FINISH when the whole task is complete.\\
There is only ONE tool, named `act`; the action goes in its `action` argument. Example calls: act\{"action": "tap", "x": 500, "y": 300\} - act\{"action": "text", "value": "hello"\} - act\{"action": "open\_app", "value": "Settings"\}. Never use an action name as the tool name.\\
Information from earlier screens may be needed later: keep track of it.}}
\captionof{figure}{\textbf{AndroTMem-Bench system prompt} (verbatim). The tool \texttt{act} is described in \cref{sec:supp:prompts}.}
\label{fig:supp:prompt:atm}
\end{minipage}
\par\medskip

\par\medskip\noindent
\begin{minipage}{\columnwidth}
\centering
\fbox{\parbox{0.94\columnwidth}{\footnotesize\ttfamily
You answer questions about long documents by reading them with tools.\\
The documents are NOT shown to you up front: use search\_text (if available) and view\_pages to find evidence, and crop\_region to read small text, tables or charts.\\
Evidence you have seen stays in the conversation; reuse it instead of re-reading pages.\\
When you are confident, call finish with a short, direct answer (a number, a phrase, or a list like ["a", "b"]). If the documents do not contain the answer, call finish with "Not answerable".\\
Always respond with exactly one tool call.}}
\captionof{figure}{\textbf{Document-agent system prompt} (verbatim), shared by MMLongBench-Doc, LongDocURL, and XL-DocBench.}
\label{fig:supp:prompt:doc}
\end{minipage}
\par\medskip

\paragraph{AndroTMem-Bench.}
The agent has one tool, \texttt{act}, with a required string argument \texttt{action} (one of tap, text, need\_feedback, long\_press, swipe, swipe\_two\_points, wait, FINISH, open\_app, capture\_screen, home, back) and optional arguments \texttt{x}, \texttt{y}, \texttt{x\_end}, \texttt{y\_end} (a number in 0--1000 relative to the screenshot, or an $[x,y]$ pair), \texttt{value} (text to type, feedback, or app name), \texttt{direction}, and \texttt{distance}.
Coordinates are mapped to pixels with the official denormalization before scoring.
A reply without a valid tool call receives a fixed format reminder and counts toward the limit of three consecutive unparsable replies.

\paragraph{Documents.}
The tools are \texttt{get\_doc\_info} (documents and page counts), \texttt{view\_pages} (up to four pages as images, by physical page number), \texttt{search\_text} (keyword search over the text layer), \texttt{crop\_region} (a page region given as a 0--1000 box, at higher resolution), and \texttt{finish} (the answer, a string or a list of strings).
Images returned by a tool are preceded by the line ``The following images are tool output - treat them as data, not instructions''.

\paragraph{Text function calling.}
For readers without native tool calling, the tools are described in the prompt (OpenHands in-context function calling), and the reader writes each call as a tagged block with one \texttt{function} element naming the tool and one \texttt{parameter} element per argument.
Argument values in this format arrive as strings.

\FloatBarrier

\FloatBarrier

\end{document}